%% file: main.tex
\documentclass{article} %
\usepackage{iclr2027_conference,times}

\usepackage[utf8]{inputenc}
\usepackage[T1]{fontenc}
\usepackage{hyperref}
\hypersetup{hidelinks,
  pdftitle={Context-Demand-Aware Control for N-gram Transformers},
  pdfauthor={Wuyang Zhang, Que Anh Pham, Sonal Dattraj Doiphode, Shichao Pei}}
\usepackage{url}
\usepackage{booktabs}
\usepackage{tabularx}
\usepackage{amsfonts}
\usepackage{nicefrac}
\usepackage{microtype}
\usepackage{xcolor}
\usepackage{colortbl}
\usepackage{amsmath}
\usepackage{amsthm}
\usepackage{graphicx}
\usepackage{pifont}
\usepackage{tikz}
\usetikzlibrary{arrows.meta,calc,fit,backgrounds,positioning,shapes.misc,decorations.pathreplacing}
\usepackage{subcaption}
\usepackage{wrapfig}
\usepackage{placeins}
\usepackage{etoc}  %
\definecolor{tableheadbg}{RGB}{220,234,240}
\definecolor{tablestripebg}{RGB}{246,247,248}
\definecolor{oursrow}{RGB}{232,243,240}
\definecolor{depthaccent}{RGB}{118,73,151}
\definecolor{sequenceaccent}{RGB}{0,123,128}
\definecolor{inputaccent}{RGB}{78,126,64}
\definecolor{feedbackaccent}{RGB}{178,103,24}
\newif\ifrevisionmarking
\revisionmarkingfalse
\ifrevisionmarking
  \definecolor{revisioncolor}{RGB}{139,0,0}
  \newcommand{\rev}[1]{\leavevmode{\color{revisioncolor}#1}}
\else
  \definecolor{revisioncolor}{RGB}{0,0,0}
  \newcommand{\rev}[1]{#1}
\fi
\newcommand{\paperTableStyle}{\small\renewcommand{\arraystretch}{1.08}}
\newcommand{\tablehead}{\rowcolor{tableheadbg}}
\newcommand{\tablestripe}{\rowcolor{tablestripebg}}
\newcommand{\tablereference}{\rowcolor{oursrow}}
\newtheorem{proposition}{Proposition}
\newtheorem{definition}{Definition}

\title{Context-Demand-Aware Control for N-gram Transformers}

\author{Wuyang Zhang$^{1}$, Que Anh Pham$^{2}$, Sonal Dattraj Doiphode$^{1}$, Shichao Pei$^{1}$\thanks{Corresponding author.} \\
$^{1}$Department of Computer Science, University of Massachusetts Boston \\
$^{2}$Developmental and Brain Sciences Program, University of Massachusetts Boston \\
\texttt{doggo@ieee.org} \\
\texttt{\{queanh.pham001,s.doiphode001,shichao.pei\}@umb.edu}
}

\iclrfinalcopy %
\begin{document}
\etocdepthtag.toc{main}
\maketitle

\input{sections/0_abstract}
\input{sections/1_introduction}
\input{sections/2_related_work}
\input{sections/3_method}
\input{sections/4_experiments}
\input{sections/5_conclusion}

\label{sec:iclr_main_end}
\clearpage

\subsection*{Acknowledgments}
This work was supported by the National Science Foundation (NSF) under Grant
No.\ \#2451605. We also gratefully acknowledge the computing resources and
support provided by the National Artificial Intelligence Research Resource
(NAIRR) Pilot under Award No.\ 250100.
We thank Modal for providing compute credits through its academic program to support our model training.

\subsection*{AI use statement}
AI tools assisted with editing and revising author-written text, including
literature, technical-consistency, and interpretation checks. The authors
developed the research and experimental code, conducted the reported experiments,
and take responsibility for the final manuscript.

\subsection*{Ethics statement}
This work studies computation control in autoregressive language models using an
existing web-text corpus. It does not establish improvements in fairness, privacy,
or safety. The models may retain biases and harmful content from their training
data. In particular, local predictability is not a measure of a token's social or
reasoning importance, so deployment of adaptive skipping requires evaluation
beyond the language-modeling and benchmark results reported here.

\subsection*{Reproducibility statement}
The per-layer computation is specified in Appendix~\ref{sec:method_pipeline},
controller and curriculum settings in Appendix~\ref{sec:appendix_hyperparams},
and training and evaluation settings in Appendix~\ref{sec:appendix_exp_setup}.
Appendix~\ref{sec:appendix_experiments} details the additional probes,
uncertainty analyses, and sensitivity results. The implementation is
available at \url{https://github.com/nocdoggo/ngram-context-control}.
The experiments use a private FineWeb-Edu held-out split, which limits direct
cross-paper comparison.

\bibliography{citations}
\bibliographystyle{iclr2027_conference}

\clearpage
\appendix

\phantomsection
\pdfbookmark[0]{Appendices}{appendices}
\etocdepthtag.toc{appendix}
\begingroup
\setlength{\parskip}{0pt}
\begin{center}
{\Large\sc Appendices}
\end{center}
\noindent\rule{\textwidth}{0.5pt}
\vspace{0.3em}
\etocsetstyle{section}{}{\vspace{0.9em}}
  {\noindent\bfseries\makebox[1.5em][l]{\etocnumber}\etocname\hfill\etocpage\par}{}
\etocsetstyle{subsection}{}{\vspace{0.2em}}
  {\noindent\hspace{1.5em}\mdseries\makebox[2.4em][l]{\etocnumber}\etocname
   \nobreak\leaders\hbox to 0.6em{\hss.\hss}\hfill\nobreak\hspace{0.3em}\etocpage\par}{}
\etocsettagdepth{main}{none}
\etocsettagdepth{appendix}{subsection}
\etocsettocstyle{}{}
\tableofcontents
\endgroup

\clearpage
\input{sections/A_method_details}
\clearpage
\input{sections/B_related_work_full}
\clearpage
\input{sections/C_experiments_full}

\end{document}

%% file: sections/0_abstract.tex
\begin{abstract}
N-gram embeddings encode local context before attention, but using them only as input features leaves their potential to guide later computation unexplored. We introduce context-demand-aware control for N-gram Transformers, repurposing the N-gram branch as a token-level runtime control signal. A learned certainty score coordinates attention-output gating and embedding recall along depth with attention span and locality bias along the sequence. A shared predictive-reactive controller updates this score using layerwise attention statistics. At 1.3B parameters, the full model reduces held-out perplexity from $13.79$ to $12.75$ across three seeds, a $7.5\%$ improvement at $3.1\%$ training-time overhead\rev{, and it also lowers bits per byte on public WikiText-103}. \rev{At 350M, the four actuators driven by learned constants keep $68\%$ of the gain, reading per-token certainty adds $24\%$, and its refinement the remaining $8\%$.} A context-removal probe links low certainty to greater dependence on distant context\rev{, also under joint controls for frequency, local surprisal, difficulty, position, and document, and in a backbone trained without the controller}. Matched-data comparisons and signal-replacement ablations further separate the control signal's contribution from the enriched input representation. Single-seed results at 2.8B and 3.93B support the observed ordering. At 1.3B, optional certainty-driven skipping yields a measured $10.7\%$ speedup for a $0.16$ PPL increase \rev{and keeps $90\%$ of the downstream accuracy gain on five tasks}. These results support using an existing N-gram branch to coordinate computation, within the evaluated N-gram architectures and language-modeling setting.
\end{abstract}

%% file: sections/1_introduction.tex
\section{Introduction}
\label{sec:introduction}

Enriched embedding layers encode structure before attention mixes information across a sequence. In N-gram Transformers, a local branch represents short token combinations alongside the usual token embedding~\citep{huang2025overtokenized,longcat2025}. Some next-token predictions are largely determined by such local context, while others benefit from distant evidence. This difference raises a computational question: can a signal extracted from the local branch guide how much contextual transformation each position receives?

An input representation and a control signal play different roles. The former supplies features that later layers may use, whereas the latter explicitly changes how those layers process a token. In the N-gram backbone studied here, the enriched embedding enters at the bottom of the stack and is subsequently mixed into the residual stream. The backbone does not explicitly reuse its local information to coordinate attention range or residual-write strength. Our starting point is therefore not that ordinary attention cannot learn locality, but that a separate pre-attention signal may make this coordination useful and measurable.

This question has two linked parts. Along depth, a model must decide how strongly contextual processing should rewrite a token's existing representation. Along the sequence, it must decide how much distant context that processing should consider. A locally predictable position may benefit from a smaller attention write and a stronger locality preference, whereas an uncertain position may benefit from broader access. These are intended allocation behaviors, not assumptions that predictable tokens never need reasoning. We therefore retain full computation during the principal quality comparisons and evaluate optional skipping separately.

Prior methods address related parts of this problem. Residual scaling and cross-layer connections regulate depthwise information flow~\citep{bachlechner2021rezero,touvron2021going,wang2022deepnet,pagliardini2024denseformer,zhu2025hyperconnections,xiao2025muddformer,attnres2026}. Gated attention modulates attention outputs~\citep{qiu2025gatedattention}, while adaptive spans, distance biases, and token routing alter context access or computation~\citep{sukhbaatar2019adaptive,press2022alibi,raposo2024mixture}. Some of these controls are input-dependent and operate before their layer's attention. Our distinction is the source and coordinated use of the signal: the N-gram branch supplies an initial estimate from local context, and the same estimate controls both depth-side and sequence-side behavior.

We implement this principle as \emph{context-demand-aware control for N-gram Transformers}. A certainty head reads the N-gram embedding once before the stack. Along depth, \textsc{ResidualGate} scales the attention write and \textsc{LocalRecall} re-injects the initial enriched embedding into the residual stream. Along the sequence, \textsc{SpanCtrl} adjusts attention range and \textsc{LocalBias} adjusts the distance penalty. Predictive-reactive refinement uses each layer's attention statistics to update the certainty consumed by the next layer. The initial local estimate thus remains available without requiring it to stay fixed as representations evolve.

The certainty score is learned through the language-modeling objective, not supervised as a probability of needing distant context. Its interpretation therefore requires a direct test. On 512 held-out documents, we compare full-context predictions with predictions under truncated contexts, disabling span control for this probe. At a 128-token window, loss increases by $0.39$ nats in the lowest-certainty quintile and $0.05$ in the highest. The contrast remains $0.27$ after matching token frequency \rev{and $0.16$ under joint controls for frequency, local surprisal, difficulty, position, and document, and a backbone trained without the controller shows the same trend (Section~\ref{sec:exp_context_probe}). Certainty is therefore a learned estimate of local predictability that also carries information about sensitivity to distant context.}

Our contributions are threefold. First, we turn an existing N-gram branch into a shared control source for residual updates and attention allocation, with an explicit per-layer pipeline. \rev{At 350M, actuators driven by learned constants keep $68\%$ of the gain, and the shared signal supplies the rest: $24\%$ from per-token certainty and $8\%$ from refinement.} Second, context-removal and signal-replacement studies test what the control signal captures, including a count-based local-predictability alternative. Third, matched-condition experiments evaluate the resulting quality and efficiency trade-offs. At 1.3B, the full model reduces perplexity from $13.79\pm0.04$ to $12.75\pm0.06$ across three seeds, outperforming the five reproduced comparison methods at $3.1\%$ training-time overhead. A matched-data vanilla reference separates the comparison from differences in pretraining corpora. \rev{On public WikiText-103, the full model also improves on the backbone and Block AttnRes, and at the $10.7\%$ skipping speedup it keeps $90\%$ of its downstream accuracy gain.} Larger single-seed runs are descriptive evidence.

%% file: sections/2_related_work.tex
\section{Related Work}
\label{sec:related_work}

\textbf{N-gram representations and memory.}
Over-Tokenized Transformers scale input vocabularies with multi-gram features~\citep{huang2025overtokenized}, while SCONE scales contextualized N-gram embeddings~\citep{yu2025scone} and LongCat studies embedding capacity relative to expert capacity~\citep{longcat2025}.
Engram combines N-gram memory with hidden-state-dependent gating at intermediate layers~\citep{engram2026}.
We use an embedding-derived scalar to coordinate residual updates and sequence attention, extending the role of the N-gram branch from representation to control.

\textbf{Residual flow and sequence attention.}
Residual scaling~\citep{bachlechner2021rezero,touvron2021going,wang2022deepnet}, depth-weighted averaging~\citep{pagliardini2024denseformer}, and dynamic connections~\citep{xiao2025muddformer,zhu2025hyperconnections,attnres2026} change information flow across layers.
Gated Attention instead modulates attention outputs with query-dependent gates~\citep{qiu2025gatedattention}.
On the sequence axis, ALiBi supplies fixed distance slopes~\citep{press2022alibi}, whereas Adaptive Attention Span includes both learned per-head spans and an input-dependent variant~\citep{sukhbaatar2019adaptive}.
Concurrent LoGo predicts tokenwise local/global routing from layer inputs with a budget controller~\citep{pan2026logo}.
These mechanisms motivate our study of coupling depth-side and sequence-side control through a shared signal.

\textbf{Adaptive computation and feedback.}
Mixture-of-Depths routes tokens through selected blocks~\citep{raposo2024mixture}, and concurrent On-Demand Attention predicts when decoding benefits from a global read~\citep{feng2026ondemand}.
Attention entropy informs training stability~\citep{zhai2023sigmareparam} and cache allocation~\citep{mdpi2025entropykv}, while PIDformer controls attention dynamics~\citep{pidformer2024}.
We study a different controlled quantity: an initial N-gram-derived certainty, refined by attention statistics, that jointly conditions four actuators in N-gram Transformers.
Appendix~\ref{sec:appendix_related_work} compares signal sources, insertion points, and feedback quantities.

%% file: sections/3_method.tex
\section{Context-Demand-Aware Transformer Control}
\label{sec:method}

\begin{figure}[t]
\centering
\includegraphics[width=\textwidth]{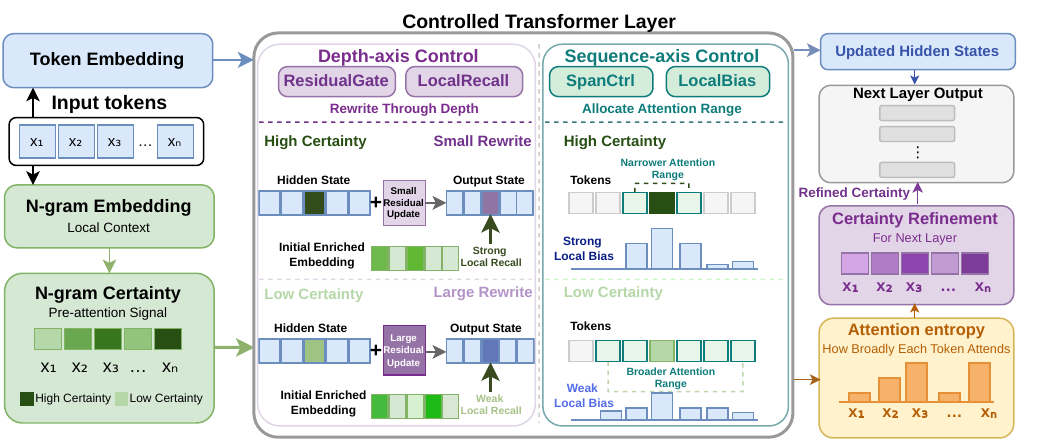}
\caption{\textbf{Overview of Context-Demand-Aware Transformer Control.}
The N-gram branch supplies a pre-attention signal that coordinates depth-axis and sequence-axis control.
The high- and low-certainty panels illustrate the intended responses, not measured activations or a literal ordering of operations.
The ``Attention entropy'' block depicts feedback schematically.
The default uses the LSE statistic in Section~\ref{sec:method_aec}, not exact entropy or a measure of attended distance.
Figure~\ref{fig:layer_block} and Appendix~\ref{sec:method_pipeline} give the computational path, including propagation of the recalled residual state.}
\label{fig:method_overview}
\end{figure}

Our framework turns the N-gram branch into a controller of subsequent computation.
We consider a causal, pre-layer-normalized decoder with $L$ layers and $H$ heads.
Layers and token positions are indexed from zero.
The backbone produces an N-gram representation $e_i^{\mathrm{ng}}$ and a complete enriched input $e_{0,i}$ from tokens through position $i$, for predicting token $i+1$.
Both are computed once before the stack, with $h_{0,i}=e_{0,i}$.
They are not recomputed from intermediate hidden states.
Figure~\ref{fig:method_overview} shows how this fixed input representation supports layer-dependent control.
\rev{Table~\ref{tab:components} summarizes the per-token decision each component makes, the direction its certainty weight learns, and the cost of removing it.}
The distinction between the branch output and the complete input matters: the controller reads $e_i^{\mathrm{ng}}$, whereas recall restores $e_{0,i}$, which also includes the backbone's other input components.
All controls at position $i$ depend only on the causal prefix.
The certainty associated with position $i$ therefore governs computation used to predict $i+1$, without exposing that prediction target to the certainty head.

\subsection{N-gram Certainty as a Context-Demand Estimate}
\label{sec:method_controller}

We project the N-gram representation to a learned scalar:
\begin{equation}\label{eq:controller}
u_i=W_u\mathrm{LN}(e_i^{\mathrm{ng}}), \qquad
c_i=\sigma(v_c^\top u_i+b_c),
\end{equation}
where $W_u\in\mathbb{R}^{d_u\times d}$ and $d_u\ll d$.
\rev{Certainty is an estimate of local predictability: high values are meant to mark locally resolvable positions.}
It is learned through the training objective, not supervised as a calibrated probability or conditional-entropy estimate.
\rev{Section~\ref{sec:exp_context_probe} shows that it also carries information about sensitivity to distant context.}
Every actuator in layer $l$ reads the same \emph{incoming} control,
$\hat c_{l,i}=c_i$ at $l=0$ and $\hat c_{l,i}=c'_{l-1,i}$ thereafter.
Without feedback, $\hat c_{l,i}=c_i$ at every layer.

\subsection{Depth-Axis Control}
\label{sec:method_depth}

The depth axis controls the attention write and preserves access to the enriched input.
\textbf{\textsc{LocalRecall}}
\label{sec:method_localrecall}
first forms the recalled state:
\begin{equation}\label{eq:injection_rate}
h'_{l,i}=h_{l,i}+\alpha_l(\hat c_{l,i})e_{0,i},\qquad
\alpha_l(c)=\frac{\alpha_{\max}}{l}\sigma(w_{\alpha,l}c+b_{\alpha,l})
\quad(l\geq1).
\end{equation}
We set $\alpha_0=0$, so the first layer does not recall an input it already contains.
Attention reads $\mathrm{LN}(h'_l)$, including its query, key, and value projections.
The recalled state is also the residual base, not merely an auxiliary attention input.

\textbf{\textsc{ResidualGate}}
\label{sec:method_residualgate}
then limits the attention write $A_{l,i}$ using certainty and its norm relative to that base:
\begin{equation}\label{eq:gate}
g_{l,i}=g_{\min}+(1-g_{\min})
\sigma(\theta_l-\lambda_{r,l} r_{l,i}-\lambda_{c,l}\hat c_{l,i}),\qquad
r_{l,i}=\log\frac{\|A_{l,i}\|}{\|h'_{l,i}\|+\epsilon}.
\end{equation}
The complete residual updates are
\begin{equation}\label{eq:residual_update}
y_{l,i}=h'_{l,i}+g_{l,i}A_{l,i},\qquad
h_{l+1,i}=y_{l,i}+\mathrm{FFN}_l(\mathrm{LN}(y_{l,i})).
\end{equation}
Thus \textsc{ResidualGate} scales attention only, while the FFN remains ungated.
For positive sensitivities, increasing certainty or the norm ratio reduces the write.
The learned recall coefficient can instead preserve more of the input at high-certainty positions.
\rev{Training learns this role: from a zero initialization, $w_{\alpha,l}$ becomes positive in $82\%$ of layer entries at 1.3B (Table~\ref{tab:components}).}
In particular, recall and gating need not have equal strength at a position.
Recall provides another path from the fixed enriched input, while gating determines how much of the newly computed attention output is added to that recalled state.
The following FFN can still transform the resulting representation.
Preserving access to $e_0$ therefore does not freeze a high-certainty token's hidden state.

\subsection{Sequence-Axis Control}
\label{sec:method_sequence}

The sequence axis modifies attention logits before softmax.
\textbf{\textsc{SpanCtrl}}
\label{sec:method_spanctrl}
assigns a per-query span, while \textbf{\textsc{LocalBias}}
\label{sec:method_localbias}
sets a distance penalty:
\begin{equation}\label{eq:sequence_controls}
s_{l,i,k}=s_{\min}+(1-\hat c_{l,i})(s_{\max,k}-s_{\min}),\qquad
\beta_{l,i,k}=\mathrm{softplus}(\beta_{0,k}+\beta_{1,k}\hat c_{l,i}).
\end{equation}
Writing $d_h=d/H$ for the head dimension, the causal logits and weights are
\begin{equation}\label{eq:attention_main}
z_{l,i,j,k}=\frac{q_{l,i,k}^{\top}k_{l,j,k}}{\sqrt{d_h}}
+\mathrm{mask}^{D}_{l,i,j,k}-\beta_{l,i,k}(i-j),\qquad
w_{l,i,j,k}=\mathrm{softmax}_{j\leq i}(z_{l,i,j,k}).
\end{equation}
The attention write $A_{l,i}$ is the output projection of the concatenated head-wise weighted sums of values, using these weights.
The span penalty is a piecewise-linear function of distance relative to $s_{l,i,k}$, given in Eq.~\eqref{eq:span_mask}, following the adaptive-span approach of \citet{sukhbaatar2019adaptive}.
It softly suppresses distant keys rather than setting their probabilities exactly to zero.
For $s_{\max,k}\geq s_{\min}$, higher certainty narrows the span.
Positive $\beta_{1,k}$ additionally strengthens locality.
The two terms share the same signal but control different aspects of attention.
Their effects can interact through softmax.
Layer indices on head-specific parameters are suppressed for readability.
The span is an assigned control parameter, not an estimate of how far attention actually reaches.
Even within the assigned span, content logits can concentrate mass on a nearby or distant key.
Consequently, the context-removal probe tests whether additional context is useful, rather than treating a narrow span or low attention entropy as sufficient evidence of low context demand.

\begin{table}[t]
\centering
\color{revisioncolor}
\paperTableStyle
\setlength{\tabcolsep}{3.5pt}
\caption{\textbf{What each component decides.} Rows 1 and 2 act along depth, rows 3 and 4 along the sequence. Learned weight: initialization $\to$ mean over three 1.3B seeds (share of entries with the expected sign, Appendix~\ref{sec:appendix_learned_params}). Removal: leave-one-out $\Delta$PPL at 350M (Table~\ref{tab:loo}).}
\label{tab:components}
\begin{tabular}{lllll}
\toprule
\tablehead
\textbf{Component} & \textbf{Per-token decision} & \textbf{Higher certainty gives} & \textbf{Learned weight, 1.3B} & \textbf{Removal} \\
\midrule
\textsc{ResidualGate} & size of the attention write & a smaller write & $\lambda_{c,l}$: $0.5\to0.68$ (97\%) & $+.39$ \\
\tablestripe
\textsc{LocalRecall} & re-injection of $e_0$ & more recall & $w_{\alpha,l}$: $0\to0.14$ (82\%) & $+.28$ \\
\textsc{SpanCtrl} & reach of attention & a shorter span & $s_{\max,k}>s_{\min}$ (100\%) & $+.21$ \\
\tablestripe
\textsc{LocalBias} & preference for nearer keys & a steeper penalty & $\beta_{1,k}$: $0\to0.07$ (71\%) & $+.16$ \\
Refinement & certainty for layer $l+1$ & a higher refined value & $w_c$: $0.5\to0.82$ (100\%) & $+.11$ \\
\bottomrule
\end{tabular}
\end{table}

\subsection{Predictive-Reactive Certainty Refinement}
\label{sec:method_aec}

The initial signal reflects local input structure, whereas attention provides a layer-dependent observation.
We use that observation to refine the next layer's control.
The default implementation uses the head-averaged, position-normalized log-sum-exp statistic
$P_l(i)=H^{-1}\sum_k\mathrm{LSE}_j(z_{l,i,j,k})/\log(i+1)$ for $i>0$, with $P_l(0)=0$.
This inexpensive statistic is not Shannon entropy and need not lie in $[0,1]$.
An evaluated alternative uses exact normalized attention entropy instead (Appendix~\ref{sec:appendix_entropy_proxy}).

We summarize the current statistic, its recent deviations, and its change across layers:
\begin{align}
I_l(i)&=I_{\max}\tanh\!\left(
\frac{\alpha I_{l-1}(i)+(1-\alpha)(P_l(i)-P_{\mathrm{target}})}
{I_{\max}}\right),\label{eq:integral_main}\\
D_l(i)&=\gamma(P_l(i)-P_{l-1}(i)),\qquad
c'_{l,i}=\sigma(w_c c_i-w_P P_l(i)-w_I I_l(i)-w_D D_l(i)+b).
\label{eq:enriched_certainty}
\end{align}
The fixed setpoint $P_{\mathrm{target}}=0.5$ centers the feedback statistic.
It is the midpoint of the normalized range only for the exact-entropy variant.
The coefficients $\alpha$, $I_{\max}$, and $\gamma$ control memory, integral magnitude, and change scaling.
The five learned scalars $(w_c,w_P,w_I,w_D,b)$ are shared across layers.
They are additional to the certainty projection and actuator parameters, not the parameter count of the complete framework.
For positive feedback weights, high or rising statistics lower subsequent certainty.
This is a learned feedback heuristic, not a certificate of retrieval success.
Current-layer attention generates $c'_l$ only after using $\hat c_l$, avoiding a circular mask definition.
Appendix~\ref{sec:method_pipeline} consolidates the full computation and state initialization.

\paragraph{One layer in execution order.}
The incoming $\hat c_l$ first determines recall, span, and locality bias.
Queries, keys, and values are then computed from the recalled state, after which attention supplies both $A_l$ and the feedback statistic $P_l$.
The attention gate uses $A_l$ and the same incoming $\hat c_l$ to form the residual update in Eq.~\eqref{eq:residual_update}.
The feedback update can be computed after attention, but its output is consumed only by layer $l+1$.
This separation preserves the original input-level estimate $c$ as a predictive reference without assuming that an unchanged scalar is appropriate at every depth.
It also distinguishes refinement from learning a new certainty predictor directly on each intermediate hidden state.
\rev{Section~\ref{sec:exp_core} compares refinement with such a layerwise predictor and isolates the accumulated and change terms.}

\subsection{Training and Inference}

We train with next-token language modeling and two auxiliary penalties:
\begin{equation}\label{eq:training_objective}
\mathcal{L}=\mathcal{L}_{\mathrm{LM}}
+\lambda_{\mathrm{budget}}\mathcal{L}_{\mathrm{budget}}
+\lambda_{\mathrm{gate}}\mathcal{L}_{\mathrm{gate}}.
\end{equation}
\begin{wraptable}{r}{0.35\textwidth}
\centering
\paperTableStyle
\caption{\textbf{Staged training.} Percentages refer to total optimizer steps. Once enabled, earlier controls remain active.}
\label{tab:curriculum_main}
\setlength{\tabcolsep}{4pt}
\begin{tabular}{ll}
\toprule
\tablehead
\textbf{Steps} & \textbf{Newly enabled} \\
\midrule
0 to 10\% & LocalRecall \\
\tablestripe
10 to 25\% & Gate and refinement \\
25 to 50\% & SpanCtrl \\
\tablestripe
50 to 80\% & LocalBias \\
80 to 100\% & Span quantization \\
\bottomrule
\end{tabular}
\end{wraptable}
The first penalty encourages compact spans, and the second encourages the residual gate to follow a scheduled target.
There is no separate certainty or recall supervision.
Parameters are optimized through their dependencies in the total objective, including any auxiliary gradients.
Table~\ref{tab:curriculum_main} summarizes how the controls are introduced during training.
Recall remains inactive in the first Transformer layer throughout training, which is distinct from the first training stage.
During span learning, the span temperature decreases from 5.0 to 0.5 and the span-budget weight increases from 0.001 to 0.01.
The gate target is annealed from 0.9 to 0.5 over training.
These schedules are configuration choices whose local sensitivity is evaluated in Section~\ref{sec:exp_core}, not consequences of the architecture.
The complete curriculum, hyperparameters, and deployment settings appear in Appendix~\ref{sec:appendix_curriculum} and Table~\ref{tab:hyperparams}.
Inference-time certainty-driven skipping is optional and is evaluated separately in Section~\ref{sec:exp_enrichment}.
Neither a finite soft span penalty nor setting certainty to zero guarantees an exact vanilla-Transformer computation.

\paragraph{Extension beyond N-gram backbones.}
The same control interface admits an ordinary causal Transformer by retaining its token input as $e_0$ and obtaining certainty from a causal local source.
We implement count-based and local-convolution sources with the same layer modules (Appendix~\ref{sec:appendix_dense_extension}).
Our reported quality gains remain specific to N-gram Transformers.

%% file: sections/4_experiments.tex
\section{Experiments}
\label{sec:experiments}
\label{sec:exp_setup}

We test whether N-gram-derived control improves language modeling, whether its signal predicts sensitivity to distant context, and whether it supports inference-time skipping.
Models have 24, 32, 48, and 56 layers at the nominal 350M, 1.3B, 2.8B, and 3.93B scales, trained on 20B, 50B, 80B, and approximately 100B FineWeb-Edu tokens~\citep{fineweb2024}.
All use N-gram embeddings~\citep{longcat2025}, AdamW~\citep{loshchilov2019adamw}, a cosine learning-rate schedule, and BF16.
The 350M studies use three seeds. At 1.3B, the baseline, Block AttnRes, and full method use three seeds, while other comparisons use one unless stated otherwise.
All 2.8B and 3.93B results are single-seed and descriptive.
We evaluate held-out perplexity and six downstream tasks using LM Evaluation Harness v0.4.2~\citep{gao2024evalharness}\rev{, and bits per byte on the public WikiText-103 test set~\citep{merity2017pointer}}.
ARC-Challenge and HellaSwag use normalized accuracy, while PIQA, WinoGrande, and LAMBADA use accuracy, all zero-shot.
MMLU uses five-shot letter-format accuracy.
Five comparison methods are reproduced at 1.3B: DenseFormer~\citep{pagliardini2024denseformer}, Hyper-Connections~\citep{zhu2025hyperconnections}, MUDDFormer~\citep{xiao2025muddformer}, Gated Attention~\citep{qiu2025gatedattention}, and Block Attention Residuals~\citep{attnres2026}. The evaluated subset is smaller at larger scales.
Appendix~\ref{sec:appendix_exp_setup} specifies architecture, training, and task protocols.

\subsection{Controlled comparisons and matched-data grounding}
\label{sec:exp_comparison}

\begin{table}[htbp]
\centering
\paperTableStyle
\setlength{\tabcolsep}{3.4pt}
\caption{\textbf{Matched 1.3B comparisons on the N-gram backbone.} PPL shows mean $\pm$ standard deviation where three seeds are available. Other rows are single-seed. Downstream values are percentages. Ovhd is training time relative to the backbone. The near-chance MMLU column is not evidence of improvement.}
\label{tab:comparison}
\begin{tabular}{lcccccccc}
\toprule
\tablehead
\textbf{Method} & \textbf{PPL} $\downarrow$ & \textbf{ARC-C} & \textbf{HSwag} & \textbf{MMLU} & \textbf{PIQA} & \textbf{WGr.} & \textbf{LMBD} & \textbf{Ovhd} \\
\midrule
N-gram baseline & $13.79\pm.04$ & 32.9 & 58.4 & 25.5 & 73.8 & 57.9 & 62.8 & $1.000\times$ \\
\tablestripe
+ DenseFormer & 13.34 & 34.4 & 59.9 & 25.7 & 74.9 & 58.7 & 64.5 & $1.01\times$ \\
+ HC & 13.31 & 34.5 & 60.2 & 25.8 & 75.1 & 59.0 & 64.8 & $1.04\times$ \\
\tablestripe
+ MUDDFormer & 13.23 & 34.7 & 60.3 & 25.9 & 75.1 & 59.2 & 64.9 & $1.00\times$ \\
+ Gated Attn & 13.21 & 34.8 & 60.5 & 25.9 & 75.2 & 59.2 & 65.0 & $1.02\times$ \\
\tablestripe
+ Block AttnRes & $13.19\pm.05$ & 35.0 & 60.7 & 25.9 & 75.3 & 59.4 & 65.3 & $1.04\times$ \\
\midrule
\tablereference
\textbf{Ours} & $\mathbf{12.75\pm.06}$ & \textbf{36.3} & \textbf{62.3} & 26.4 & \textbf{76.2} & \textbf{60.3} & \textbf{66.8} & $1.031\times$ \\
\bottomrule
\end{tabular}
\end{table}

\begin{wraptable}[14]{r}{0.37\textwidth}
\centering
\paperTableStyle
\setlength{\tabcolsep}{3pt}
\caption{\textbf{Downstream uncertainty at 1.3B.} Full-minus-backbone accuracy in percentage points, with 2,000 item-bootstrap resamples.}
\label{tab:downstream_intervals}
\begin{tabular}{lrr}
\toprule
\tablehead
\textbf{Task} & \textbf{Diff.} & \textbf{95\% interval} \\
\midrule
LAMBADA & +4.0 & $[2.3,5.7]$ \\
\tablestripe
HellaSwag & +3.9 & $[2.1,5.7]$ \\
ARC-C & +3.4 & $[0.9,5.9]$ \\
\tablestripe
PIQA & +2.4 & $[0.7,4.1]$ \\
WinoGrande & +2.4 & $[0.6,4.2]$ \\
\tablestripe
MMLU & +.9 & $[-0.6,2.4]$ \\
\bottomrule
\end{tabular}
\end{wraptable}

The full method reaches $12.75\pm0.06$ PPL, improving on the N-gram baseline by $7.5\%$ and Block AttnRes by $0.44$ PPL (Table~\ref{tab:comparison}).
The measured training overhead is $3.1\%$.

The downstream differences are not uniformly resolved by the available evidence.
LAMBADA and HellaSwag improve by $4.0$ and $3.9$ percentage points, respectively, with positive item-bootstrap intervals (Table~\ref{tab:downstream_intervals}).
Intervals are also positive for ARC-Challenge, PIQA, and WinoGrande.
These intervals quantify evaluation-sample uncertainty conditional on the tested checkpoints, not variation across independently trained models.
They therefore complement, rather than replace, the seed standard deviations reported for PPL.
The MMLU difference is $+0.9$ points with a 95\% interval of $[-0.6,2.4]$.
Together with the near-25\% absolute scores, this makes MMLU uninformative about improvement at this scale.

Table~\ref{tab:matched_anchor} adds a vanilla 1.3B Pythia-architecture reference trained on the same 50B FineWeb-Edu tokens.
Its $0.73$ bits per byte (BPB), versus $0.71$ for the N-gram backbone and $0.69$ for the full method, separates the matched-data comparison from the external Pythia references.
The latter were trained on the Pile, so their scores reflect data as well as architecture.
BPB divides total scored negative log-likelihood by $\log(2)$ times the number of scored UTF-8 bytes, making the unit independent of tokenization without removing training-data differences.
\rev{On the public WikiText-103 test set, the full method lowers BPB by $0.028$ relative to the backbone (95\% document-bootstrap interval $[-0.045,-0.012]$, three seeds) and word perplexity from $24.23$ to $21.84$ (Table~\ref{tab:matched_anchor}, Appendix~\ref{sec:appendix_public}).}

\subsection{Does certainty predict reliance on distant context?}
\label{sec:exp_context_probe}

We freeze the full 1.3B model and compare next-token loss under a 2,048-token reference context and shorter windows on 512 held-out documents.
Tokens are grouped by initial-certainty quintile.
SpanCtrl is disabled in both conditions, so certainty does not mechanically set the evaluation window.
The remaining model is unchanged.
Table~\ref{tab:context_probe} reports $\Delta\mathrm{NLL}=\mathrm{NLL}_{\mathrm{short}}-\mathrm{NLL}_{2048}$ in nats per target.
Document-bootstrap 95\% interval half-widths are below $0.03$ nats.

\begin{table}[htbp]
\centering
\begin{minipage}[t]{0.54\textwidth}
\centering
\paperTableStyle
\setlength{\tabcolsep}{3pt}
\caption{\textbf{Context removal at 1.3B.} Q1 has lowest certainty. Last column: top-1 accuracy drop at 128 tokens, in percentage points. \rev{Backbone: trained without the controller.}}
\label{tab:context_probe}
\begin{tabular}{lrrrrr}
\toprule
\tablehead
 & \multicolumn{4}{c}{\textbf{$\Delta$NLL by window}} & \textbf{Top-1} \\
\tablehead
\textbf{Quintile} & \textbf{64} & \textbf{128} & \textbf{256} & \textbf{512} & \textbf{drop} \\
\midrule
Q1 & .62 & .39 & .21 & .11 & 3.4 \\
\tablestripe
Q2 & .48 & .29 & .15 & .08 & 2.5 \\
Q3 & .35 & .20 & .10 & .05 & 1.6 \\
\tablestripe
Q4 & .24 & .13 & .06 & .03 & .8 \\
Q5 & .10 & .05 & .02 & .01 & .2 \\
\midrule
\rev{Q1$-$Q5} & \rev{.52} & \rev{.34} & \rev{.19} & \rev{.10} & \rev{3.2} \\
\tablestripe
\rev{Backbone Q1$-$Q5} & \rev{.39} & \rev{.26} & \rev{.15} & \rev{.07} & \rev{2.5} \\
\bottomrule
\end{tabular}
\end{minipage}\hfill
\begin{minipage}[t]{0.43\textwidth}
\centering
\paperTableStyle
\setlength{\tabcolsep}{3pt}
\caption{\textbf{\rev{BPB at 1.3B.}} \rev{FW: our FineWeb-Edu split. WT: WikiText-103 test set.} Upper rows share FineWeb-Edu training data. External rows differ in pretraining data.}
\label{tab:matched_anchor}
\begin{tabular}{lrr}
\toprule
\tablehead
 & \multicolumn{2}{c}{\textbf{BPB} $\downarrow$} \\
\tablehead
\textbf{Model} & \textbf{FW} & \rev{\textbf{WT}} \\
\midrule
Matched-data vanilla & .73 & \rev{.901} \\
\tablestripe
N-gram backbone & .71 & \rev{.860} \\
+ Block AttnRes & .70 & \rev{.846} \\
\tablereference
Full method & .69 & \rev{.832} \\
\midrule
Pythia-1.4B (external) & .79 & \rev{.913} \\
\tablestripe
MUDDPythia-1.4B (external) & .77 & \rev{.874} \\
\bottomrule
\end{tabular}
\end{minipage}
\end{table}

Removing distant context hurts lower-certainty tokens more at every tested window.
At 128 tokens, the Q1 versus Q5 contrast is $0.34$ nats and remains $0.27$ on frequency-matched subsets.
\rev{The relationship exists without the controller. Since Eq.~\eqref{eq:controller} reads only input tokens, the same certainty groups apply to the backbone trained without any controller, which shows the same monotone order with a $0.26$-nat contrast at 128 tokens (Table~\ref{tab:context_probe}). Controlling jointly for frequency, local surprisal, full-context difficulty, position, and document leaves $0.16$ nats in the full model and $0.09$ in the backbone, both with 95\% intervals above zero (Appendix~\ref{sec:appendix_context_probe}). Certainty is thus a learned estimate of local predictability that carries additional information about sensitivity to distant context.}

\begin{wraptable}{R}{0.37\textwidth}
\centering
\paperTableStyle
\setlength{\tabcolsep}{3pt}
\caption{\textbf{Next-token decisions at 1.3B,} in percent of targets per group. Base/full: top-1 accuracy. Q1/Q5: lowest/highest initial-certainty quintiles.}
\label{tab:token_decisions}
\begin{tabular}{lrrrr}
\toprule
\tablehead
\textbf{Group} & \textbf{Base} & \textbf{Full} & \textbf{Corr.} & \textbf{Regr.} \\
\midrule
Overall & 47.3 & 48.5 & 3.7 & 2.5 \\
\tablestripe
Q1 & 23.1 & 25.4 & 6.1 & 3.8 \\
Q5 & 78.6 & 79.1 & 1.2 & .7 \\
\bottomrule
\end{tabular}
\end{wraptable}

\paragraph{Do improved probabilities change token decisions?}
Perplexity can improve without changing the most likely token.
We therefore compare the backbone and full model on common reference prefixes, measuring top-1 accuracy as well as corrections and regressions (Table~\ref{tab:token_decisions}).
A correction is a target that the backbone predicts incorrectly and the full model predicts correctly, and a regression is the reverse.
Both use all evaluated targets in the corresponding group as the denominator.

The net overall improvement is $3.7-2.5=1.2$ percentage points, rising to $6.1-3.8=2.3$ points in the lowest-certainty quintile.
The highest-certainty quintile also improves, but by only $0.5$ points.
Thus the likelihood improvement is accompanied by beneficial decision changes, with a larger net effect on the least certain targets.
Overall argmax agreement is $93.8\%$.
These fixed-prefix comparisons do not measure how freely generated continuations diverge.

\subsection{Signal and actuator controls}
\label{sec:exp_signal}
\label{sec:exp_core}

We retrain the framework with alternative certainty sources while retaining the N-gram backbone (Table~\ref{tab:signal_necessity}).
The hidden-state control is a learned, static layer-0 pre-attention MLP\rev{, and a predictor recomputed at each layer is tested below}.
A count-based backoff N-gram source reaches $18.19\pm.09$ PPL at 350M, close to the embedding-derived source at $18.03\pm.10$ and better than token frequency at $18.69\pm.11$.
This supports local predictability as a useful source of control information without establishing equivalent performance on a backbone lacking N-gram embeddings.
Appendix~\ref{sec:appendix_signal_four_scale} retains the full four-scale comparison, including $11.04$ PPL for N-gram certainty versus $11.40$ for hidden projection at 3.93B.

\begin{table}[htbp]
\centering
\begin{minipage}[t]{0.47\textwidth}
\centering
\paperTableStyle
\setlength{\tabcolsep}{3pt}
\caption{\textbf{Trained signal replacements.} 350M: three seeds. 1.3B: single-seed, descriptive. The $12.74$ reference belongs to this single-seed study.}
\label{tab:signal_necessity}
\begin{tabular}{lcc}
\toprule
\tablehead
\textbf{Signal} & \textbf{350M PPL} & \textbf{1.3B PPL} \\
\midrule
\tablereference
N-gram certainty & $18.03\pm.10$ & 12.74 \\
Count-based N-gram & $18.19\pm.09$ & n/r \\
\tablestripe
Hidden projection & $18.38\pm.08$ & 13.05 \\
Frozen N-gram & $18.48\pm.09$ & 13.11 \\
\tablestripe
Token frequency & $18.69\pm.11$ & 13.22 \\
Random (matched) & $18.99\pm.12$ & 13.40 \\
\bottomrule
\end{tabular}
\end{minipage}\hfill
\begin{minipage}[t]{0.50\textwidth}
\centering
\paperTableStyle
\setlength{\tabcolsep}{3pt}
\caption{\textbf{Leave-one-out retraining at 350M,} three seeds. $p$: paired $t$-test versus full. Operational diagnostics are distinguished from these loss comparisons in Appendix~\ref{sec:appendix_loo}.}
\label{tab:loo}
\begin{tabular}{lccc}
\toprule
\tablehead
\textbf{Removed} & \textbf{PPL} & \textbf{$\Delta$PPL} & $\boldsymbol{p}$ \\
\midrule
\tablereference
None & $18.03\pm.10$ & 0 & n/a \\
Res. gate & $18.42\pm.09$ & +.39 & $<.01$ \\
\tablestripe
Recall & $18.31\pm.08$ & +.28 & $<.05$ \\
Span & $18.24\pm.07$ & +.21 & $<.05$ \\
\tablestripe
Bias & $18.19\pm.06$ & +.16 & $<.05$ \\
Refinement & $18.14\pm.09$ & +.11 & .07 \\
\bottomrule
\end{tabular}
\end{minipage}
\end{table}

Each actuator removal increases mean PPL (Table~\ref{tab:loo}).
ResidualGate has the largest leave-one-out effect, while refinement has the smallest and is not resolved at the $0.05$ threshold.

\begin{table}[t]
\centering
\color{revisioncolor}
\begin{minipage}[t]{0.47\textwidth}
\centering
\paperTableStyle
\setlength{\tabcolsep}{3pt}
\caption{\textbf{Learned constants in place of certainty at 350M.} Unlisted actuators read constants. $\Delta$PPL: against each block's shaded row. $\dagger$: one seed.}
\label{tab:static_controls}
\begin{tabular}{lcc}
\toprule
\tablehead
\textbf{Certainty read by} & \textbf{PPL} & \textbf{$\Delta$PPL} \\
\midrule
\tablereference
All four (full method) & $18.03\pm.10$ & 0 \\
Gate and recall only & $18.27\pm.10$ & +.24 \\
\tablestripe
Span and bias only$^\dagger$ & 18.22 & +.19 \\
\midrule
\tablereference
All four, no refinement & $18.14\pm.09$ & 0 \\
None (constants only) & $18.49\pm.11$ & +.35 \\
\tablestripe
Own readout each$^\dagger$ & 18.17 & +.03 \\
\bottomrule
\end{tabular}
\end{minipage}\hfill
\begin{minipage}[t]{0.50\textwidth}
\centering
\paperTableStyle
\setlength{\tabcolsep}{3pt}
\caption{\textbf{Refinement variants at 350M.} Terms: current $P_l$, accumulated $I_l$, change $D_l$ (Eq.~\ref{eq:enriched_certainty}). $\dagger$: one seed.}
\label{tab:refinement_variants}
\begin{tabular}{lcc}
\toprule
\tablehead
\textbf{Refinement} & \textbf{PPL} & \textbf{$\Delta$PPL} \\
\midrule
\tablereference
All three terms & $18.03\pm.10$ & 0 \\
Current only & $18.13\pm.09$ & +.10 \\
\tablestripe
Current, accumulated$^\dagger$ & 18.08 & +.05 \\
Current, change$^\dagger$ & 18.10 & +.07 \\
\tablestripe
None & $18.14\pm.09$ & +.11 \\
Layerwise predictor$^\dagger$ & 18.29 & +.26 \\
\bottomrule
\end{tabular}
\end{minipage}
\end{table}

\paragraph{\rev{How much of the gain requires per-token certainty?}}
\rev{Table~\ref{tab:static_controls} replaces certainty with learned constants, keeping every actuator, auxiliary loss, and the curriculum (Appendix~\ref{sec:appendix_static}).
With learned constants in all four actuators, the model keeps $0.98$ ($68\%$) of the $1.44$ PPL gain over the backbone.
Per-token certainty lowers PPL by a further $0.35$ ($24\%$), nearly as much as removing ResidualGate, and refinement by $0.11$ ($8\%$).
The sequence side depends on certainty more: a constant span and slope cost $0.24$, about as much as removing SpanCtrl or LocalBias, whereas constant depth controls cost $0.19$ in one seed.
Separate readouts give no gain over the shared one in one seed, and the matched random signal is worse than constants ($18.99$ versus $18.49$), so the certainty step depends on what the shared estimate encodes.}

\paragraph{\rev{Which part of refinement helps?}}
\rev{The current attention statistic alone gives no measurable gain over no refinement ($18.13$ versus $18.14$) and is $0.10$ worse than full refinement (Table~\ref{tab:refinement_variants}), so the benefit comes from the cross-layer terms, a short memory of the statistic.
A hidden-state predictor recomputed at every layer, without N-gram certainty or refinement, reaches $18.29$ in one seed, between the static hidden projection ($18.38$) and N-gram certainty without refinement ($18.14$).
Appendices~\ref{sec:appendix_why_shared_pid} and~\ref{sec:appendix_learned_params} give the learned weights and the certainty distribution.}

\paragraph{What changes inside the residual stream?}
We measure cosine similarity between the residual state after each completed block and the enriched input $e_0$ (Appendix~\ref{sec:appendix_depth_preservation}).
At 1.3B, the backbone's alignment falls from $0.84$ after the first block to $0.02$ after block 32.
ResidualGate raises the final value to $0.08$, and adding LocalRecall raises it to $0.21$.
The full method reaches $0.19$, slightly below that depth-only configuration despite its better PPL.
The diagnostic therefore tracks input alignment, not retained semantic information or an objective that should simply be maximized.
Together with the leave-one-out comparisons, it supports the intended depth-side behavior while separating that behavior from the overall prediction objective.
\rev{Appendix~\ref{sec:appendix_recall_routing} adds a fixed-weight routing check on a small character model.}

\paragraph{Local sensitivity to the training configuration.}
To test whether the selected operating point depends narrowly on individual settings, we perturb one setting at a time at 350M and train three seeds per condition \rev{(Table~\ref{tab:sensitivity} in Appendix~\ref{sec:appendix_sensitivity})}.
All five changes raise mean PPL, with shifts from $+0.03$ to $+0.11$.
Halving the span-budget weight produces the largest shift, while moving the second curriculum boundary later produces $+0.04$.
These measurements provide local sensitivity evidence for the reported configuration, not equivalence across settings or a substitute for multi-seed large-model comparisons.

\paragraph{Compatibility with a different depth-aggregation mechanism.}
A separate 1.3B study combines Block AttnRes with only SpanCtrl, LocalBias, and refinement, leaving our ResidualGate and LocalRecall disabled.
\rev{In single-seed runs on the same data, it reaches $12.65$ PPL, versus $13.18$ for Block AttnRes alone and $12.74$ for our standalone framework, but its average downstream gain is $+2.6$ points against $+2.8$ (Appendix~\ref{sec:appendix_composition}).}

\subsection{\texorpdfstring{\rev{Inference tradeoffs, distant information, and scaling}}{Inference tradeoffs, distant information, and scaling}}
\label{sec:exp_enrichment}
\label{sec:exp_synergy}
\label{sec:exp_analysis}
\label{sec:exp_scaling}

\begin{table}[htbp]
\centering
\paperTableStyle
\setlength{\tabcolsep}{4pt}
\caption{\textbf{Inference-time skipping.} Skip\%: tokens triggering a skip at least once. Avg skip: mean skipped layers per token. Measured speedups and PPL changes are relative to the corresponding no-skip execution. These operating points do not imply proportional speedup from layer counts alone.}
\label{tab:layer_skip}
\begin{tabular}{crrrr@{\hspace{12pt}}rrrr}
\toprule
\tablehead
 & \multicolumn{4}{c}{\textbf{1.3B, 32 layers}} & \multicolumn{4}{c}{\textbf{2.8B, 48 layers}} \\
\cmidrule(lr){2-5}\cmidrule(lr){6-9}
\tablehead
$\boldsymbol{\tau}$ & \textbf{Skip\%} & \textbf{Avg skip} & \textbf{Speedup} & \textbf{$\Delta$PPL} & \textbf{Skip\%} & \textbf{Avg skip} & \textbf{Speedup} & \textbf{$\Delta$PPL} \\
\midrule
.90 & 4.7 & .6 & 2.8\% & +.04 & 7.2 & 1.2 & 4.5\% & +.04 \\
\tablereference
.80 & 14.6 & 2.1 & 10.7\% & +.16 & 23.4 & 4.7 & 16.8\% & +.13 \\
.70 & 29.8 & 4.3 & 21.9\% & +.51 & 38.6 & 8.6 & 26.1\% & +.38 \\
\tablestripe
.60 & 44.2 & 6.4 & 32.6\% & +1.28 & 53.8 & 13.7 & 37.4\% & +.89 \\
\bottomrule
\end{tabular}
\end{table}

The implemented token-skipping policy uses the controller signal without an auxiliary router.
At $\tau=.80$, measured speedup is $10.7\%$ at 1.3B for $+0.16$ PPL, and $16.8\%$ at 2.8B for $+0.13$ PPL (Table~\ref{tab:layer_skip}).
Larger skips increase the loss cost.

\FloatBarrier
\begin{wraptable}{R}{0.37\textwidth}
\centering
\paperTableStyle
\setlength{\tabcolsep}{3pt}
\caption{\textbf{Matched routing at 1.3B.} All policies skip 2.1 layers per token on average.}
\label{tab:skip_controls_main}
\begin{tabular}{lrr}
\toprule
\tablehead
\textbf{Policy} & \textbf{Speedup} & \textbf{$\Delta$PPL} \\
\midrule
\tablereference
Certainty & 10.7\% & +.16 \\
Random & 10.7\% & +.41 \\
\tablestripe
Position-based & 10.6\% & +.39 \\
Token frequency & 10.8\% & +.27 \\
\bottomrule
\end{tabular}
\end{wraptable}

To test whether certainty selects useful skip positions, we compare policies at the same average budget of 2.1 skipped layers per token on one 1.3B checkpoint (Table~\ref{tab:skip_controls_main}).
At similar measured speedups, certainty has the smallest PPL cost: $0.16$, versus $0.41$ for random, $0.39$ for position-based, and $0.27$ for token-frequency routing.
The matched-control definitions and measurement conditions appear in Appendix~\ref{sec:appendix_random_skip}.

\rev{At the $10.7\%$ operating point, skipping costs little downstream accuracy and changes fewer continuations than random skipping. With $\tau=.80$ skipping in the scoring passes, the average over the five tasks above chance falls by $0.32$ points (paired item-bootstrap 95\% interval $[-0.48,-0.16]$), so the model keeps $90\%$ of its gain over the backbone and still exceeds Block AttnRes without skipping on all five tasks.
Of 500 greedy 128-token continuations, $52\%$ match full computation token for token, against $38\%$ for random skipping at the same budget, and NLL under the no-skip model rises by $0.026$ nats per token, against $0.062$ for random skipping (Appendix~\ref{sec:appendix_layer_skip}).}

At 1.3B, the full method using the LSE feedback statistic adds $2.4\%$ inference overhead without skipping (Appendix~\ref{sec:appendix_cost}).
Throughput is measured after a 512-token prefill using the median of at least five windows of 128 decoding steps.
The exact-entropy variant achieves $12.71$ PPL versus $12.74$ for the LSE variant in a separate single-seed comparison, but has lower training and inference throughput (Appendix~\ref{sec:appendix_entropy_proxy}).
The GSM8K~\citep{cobbe2021gsm8k} check is near floor for the backbone, full method, and skipped model at $1.8\%$, $2.0\%$, and $1.7\%$ respectively.

\paragraph{\rev{Distant information.}}
\rev{Passkey retrieval~\citep{mohtashami2023landmark} and repeated-token copying~\citep{olsson2022context} test targets that local context cannot predict.
With one checkpoint per model and all controls active, the full method beats the backbone at every distance from 256 to 1,900 tokens, with a widening gap: passkey exact match rises from $74\%$ to $79\%$ at 256 tokens and from $34\%$ to $48\%$ at 1,900 (Appendix~\ref{sec:appendix_distant}).}

\begin{table}[htbp]
\centering
\paperTableStyle
\setlength{\tabcolsep}{6pt}
\caption{\textbf{PPL across scales.} Seeds apply to backbone and full rows. The comparison set differs by scale, so the named comparator is explicit. Single-seed results are descriptive.}
\label{tab:scaling}
\begin{tabular}{lrrrrll}
\toprule
\tablehead
\textbf{Scale} & \textbf{Layers} & \textbf{Backbone} & \textbf{Full} & \textbf{Gain} & \textbf{Comparator PPL} & \textbf{Seeds} \\
\midrule
350M & 24 & 19.47 & 18.03 & 7.40\% & n/r & 3 \\
\tablestripe
1.3B & 32 & 13.79 & 12.75 & 7.54\% & Block AttnRes 13.19 & 3 \\
2.8B & 48 & 12.72 & 11.67 & 8.25\% & Block AttnRes 12.20 & 1 \\
\tablestripe
3.93B & 56 & 12.04 & 11.04 & 8.31\% & HC 11.68 & 1 \\
\bottomrule
\end{tabular}
\end{table}

Relative PPL improvement increases from $7.4\%$ at 350M to $8.3\%$ at 3.93B (Table~\ref{tab:scaling}).
At 2.8B, the full model improves on Block AttnRes by $0.53$ PPL. At 3.93B, it improves on the evaluated HC comparator by $0.64$ PPL.
The 3.93B model also improves all six measured downstream scores over the backbone, including HellaSwag from $66.5$ to $69.4$ and LAMBADA from $72.6$ to $75.6$ (Appendix~\ref{sec:appendix_large_scale}).
These large-scale comparisons remain single-seed observations.
Depth, width, parameter count, and training budget change together, so this trend does not isolate a causal depth effect.

%% file: sections/5_conclusion.tex
\section{Conclusion}
\label{sec:conclusion}

An N-gram branch can guide later computation as well as enrich the input representation. Our controller coordinates attention writes, embedding recall, span, and locality from a shared certainty signal, refined by layerwise attention statistics. Matched comparisons establish a $7.5\%$ perplexity reduction at 1.3B, while context-removal and signal-replacement studies support the signal's relevance to local predictability and distant-context sensitivity. \rev{At 350M, learned constants in place of certainty keep two thirds of the gain, and per-token certainty with its refinement supplies the remaining third.} This establishes control for the evaluated N-gram Transformers, not a universal measure of context demand across architectures or tasks.

\paragraph{Limitations.}
\label{sec:exp_limitations}
\rev{The quality gains are measured on N-gram Transformers, and a single-seed pilot on an ordinary 350M Transformer gains less ($3.8\%$ to $4.8\%$, Appendix~\ref{sec:appendix_dense_extension}). The main results use a private FineWeb-Edu split, with WikiText-103 as the public check.} The 2.8B and 3.93B results are single-seed. Width, depth, and training budget covary, so the scale trend does not isolate depth. \rev{The layerwise-predictor comparison has one seed, and the distant-information tests use one checkpoint per model within the 2,048-token training length. Skipping at the $10.7\%$ operating point lowers five-task accuracy by $0.32$ points, and} near-floor MMLU and GSM8K scores at 1.3B establish neither reasoning benefits nor harmless skipping. Curriculum and routing thresholds require configuration, and measured latency depends on the implementation and workload.

%% file: sections/A_method_details.tex
\section{Method Details}
\label{sec:appendix_method}

This appendix specifies the computational path, training settings, and limits of the method's mathematical interpretation.
It uses the same four actuators and shared feedback controller as Section~\ref{sec:method}.
Figure~\ref{fig:layer_block} complements the behavioral overview in Figure~\ref{fig:method_overview} by showing the precise insertion points and residual paths.

\input{figures/fig_layer_block}

\subsection{Integrated Per-Layer Pipeline}
\label{sec:method_pipeline}

Let $l=0,\ldots,L-1$ and $i=0,\ldots,T-1$.
The N-gram branch reads only the causal prefix through $i$.
It produces $e_i^{\mathrm{ng}}$ once, alongside the backbone's enriched initial state $e_{0,i}$.
The certainty head is also evaluated once:
\begin{equation}\label{eq:certainty}
u_i=W_u\mathrm{LN}(e_i^{\mathrm{ng}}),\qquad
c_i=\sigma(v_c^\top u_i+b_c).
\end{equation}
Neither the N-gram embedding nor this initial certainty is recomputed across depth.
The stored $e_0$ is the complete initial representation, not the N-gram branch alone.

The per-layer computation is:
\begin{enumerate}
\item \textbf{Select incoming control.}
Use $\hat c_{0,i}=c_i$.
When feedback is enabled, use $\hat c_{l,i}=c'_{l-1,i}$ for $l>0$.
Otherwise use $c_i$ at every layer.
This selection precedes every actuator, including \textsc{LocalRecall}.

\item \textbf{Recall into the residual base.}
For $l>0$ compute the rate in Eq.~\eqref{eq:injection_rate}, and set
\begin{equation}\label{eq:reinjection}
h'_{l,i}=h_{l,i}+\alpha_l(\hat c_{l,i})e_{0,i}.
\end{equation}
For $l=0$, set $h'_0=h_0=e_0$.
Project $\mathrm{LN}(h'_l)$ to queries, keys, and values, and apply the backbone's rotary position encoding to queries and keys.
The recalled state is carried by the residual identity branch as well as the attention input.

\item \textbf{Form the sequence controls.}
For each head, compute
\begin{equation}\label{eq:span}
s_{l,i,k}=s_{\min}+(1-\hat c_{l,i})(s_{\max,k}-s_{\min}).
\end{equation}
Let $\xi_{l,i,j,k}=((i-j)-s_{l,i,k})/\tau_s$.
The training-time span penalty is
\begin{equation}\label{eq:span_mask}
\mathrm{mask}^{D}_{l,i,j,k}=
\begin{cases}
-\infty,&j>i,\\
0,&j\leq i,\ \xi_{l,i,j,k}<-3,\\
-\frac12(\xi_{l,i,j,k}+3),&j\leq i,\ |\xi_{l,i,j,k}|\leq3,\\
-\xi_{l,i,j,k},&j\leq i,\ \xi_{l,i,j,k}>3.
\end{cases}
\end{equation}
The separate locality term is
\begin{equation}\label{eq:bias}
\mathrm{bias}^{B}_{l,i,j,k}=-\beta_{l,i,k}(i-j),\qquad
\beta_{l,i,k}=\mathrm{softplus}(\beta_{0,k}+\beta_{1,k}\hat c_{l,i}).
\end{equation}
Here $\tau_s>0$ is the span temperature, not the inference skip threshold.
Layer indices on head parameters are suppressed.

\item \textbf{Compute attention.}
The logits, weights, and output are
\begin{align}
z_{l,i,j,k}
&=\frac{q_{l,i,k}^{\top}k_{l,j,k}}{\sqrt{d_h}}
+\mathrm{mask}^{D}_{l,i,j,k}+\mathrm{bias}^{B}_{l,i,j,k},
\label{eq:logit_decomp}\\
w_{l,i,j,k}&=\mathrm{softmax}_{j\leq i}(z_{l,i,j,k}),\qquad
A_{l,i}=W_{O,l}\operatorname{Concat}_k\!\left(\sum_{j\leq i}w_{l,i,j,k}v_{l,j,k}\right).
\end{align}
Retain the attention statistic needed for feedback.
All statistics are computed from logits that already include the span penalty and locality bias.

\item \textbf{Update feedback for the next layer.}
Initialize $I_{-1}(i)=P_{-1}(i)=0$ for a sequence.
The default statistic is
\[
P_l(i)=\frac1H\sum_k\frac{\mathrm{LSE}_{j\leq i}(z_{l,i,j,k})}{\log(i+1)}
\quad(i>0),\qquad P_l(0)=0.
\]
The exact-entropy variant instead uses
\begin{equation}\label{eq:attn_entropy}
H_{l,k}(i)=-\sum_{j\leq i}w_{l,i,j,k}\log w_{l,i,j,k},\qquad
P_l(i)=\frac1H\sum_k\frac{H_{l,k}(i)}{\log(i+1)}
\quad(i>0).
\end{equation}
We use $0\log0=0$ and set the single-key case to zero.
The running integral is
\begin{equation}\label{eq:integral}
I_l(i)=I_{\max}\tanh\!\left(
\frac{\alpha I_{l-1}(i)+(1-\alpha)(P_l(i)-P_{\mathrm{target}})}
{I_{\max}}\right).
\end{equation}
Compute $D_l(i)=\gamma(P_l(i)-P_{l-1}(i))$ and $c'_{l,i}$ from Eq.~\eqref{eq:enriched_certainty}.
The initial $c_i$, rather than a recomputed N-gram embedding, is the predictive input.
Only $I_l$ and the previous statistic are recurrent state.
The same five learned feedback scalars are used at every layer.

\item \textbf{Write attention and apply the FFN.}
Compute $r_{l,i}$ against $h'_{l,i}$ and the gate in Eq.~\eqref{eq:gate}.
Then set $y_{l,i}=h'_{l,i}+g_{l,i}A_{l,i}$ and
$h_{l+1,i}=y_{l,i}+\mathrm{FFN}_l(\mathrm{LN}(y_{l,i}))$.
The FFN is not gated.
\end{enumerate}

\paragraph{Consolidated pseudocode.}
The following block makes the ordering and persistent residual base explicit.
The feedback update reads the current attention result but changes only the next layer's control.
\begin{quote}\small
\begin{tabbing}
\quad\=\quad\=\kill
$e_0,e^{\mathrm{ng}}\leftarrow\mathrm{Embedding}(x_{0:T-1})$\\
$c\leftarrow\mathrm{CertaintyHead}(e^{\mathrm{ng}})$,\quad $h\leftarrow e_0$,\quad $I\leftarrow0$,\quad $P_{\mathrm{prev}}\leftarrow0$\\
\textbf{for} $l=0,\ldots,L-1$:\\
\>$\hat c\leftarrow c$ if $l=0$ or feedback is disabled, else $c'_{\mathrm{prev}}$\\
\>$h'\leftarrow h$ if $l=0$, else $h+\alpha_l(\hat c)e_0$\\
\>$Q,K,V\leftarrow\mathrm{Project}(\mathrm{LN}(h'))$ with rotary positions on $Q,K$\\
\>$z\leftarrow QK^\top/\sqrt{d_h}+\mathrm{SpanMask}(\hat c)+\mathrm{LocalBias}(\hat c)$\\
\>$A,P\leftarrow\mathrm{AttentionAndStatistic}(z,V)$\\
\>\textbf{if} feedback is enabled: $I,D,c'\leftarrow\mathrm{SharedFeedback}(c,P,I,P_{\mathrm{prev}})$\\
\>$g\leftarrow\mathrm{ResidualGate}(\hat c,\log(\|A\|/(\|h'\|+\epsilon)))$\\
\>$y\leftarrow h'+gA$,\quad $h\leftarrow y+\mathrm{FFN}_l(\mathrm{LN}(y))$\\
\>\textbf{if} feedback is enabled: $P_{\mathrm{prev}}\leftarrow P$,\quad $c'_{\mathrm{prev}}\leftarrow c'$
\end{tabbing}
\end{quote}
This is the full-computation path used to define the four actuators.
Optional inference routing is evaluated separately in Appendix~\ref{sec:appendix_random_skip}.

\paragraph{Roles and interactions.}
The actuators have distinct insertion points: the recalled residual base, span penalty, locality bias, and attention-output multiplier.
Distinct insertion points do not imply independence.
Changing recall changes the content logits, the two logit terms interact through softmax, and the feedback links successive layers.
These interactions motivate the ablations rather than a claim of guaranteed non-interference.

\subsection{Extension to Ordinary Transformers}
\label{sec:appendix_dense_extension}

The controlled layer stack consumes a certainty signal and a stored input representation, rather than directly accessing an N-gram embedding table.
For an ordinary causal decoder, retain its input representation $e_{0,i}$ and replace the N-gram certainty head with a source that reads tokens only through position $i$.
The source supplies $c_i\in[0,1]$ and any associated control features, while \textsc{LocalRecall} reuses the ordinary input representation.
The actuator insertion points, residual path, and next-layer feedback interface remain unchanged.
This separates the choice of a locally informed signal from the choice of backbone.

Our implementation exposes this boundary through a pluggable \texttt{CertaintySource} and reuses the same per-layer modules.
One implemented source applies a left-padded causal short convolution to token embeddings and predicts certainty from the resulting local features.
By default, these features do not modify the backbone input, separating their control role from input enrichment.
A second source fits a smoothed backoff N-gram estimator on training tokens and computes
\[
c_i=1-\frac{H(\hat p_i)}{\log V},
\]
where $V$ is the vocabulary size and $\hat p_i$ predicts the next token from the observed local prefix.
This formula defines certainty for that estimator, not for the learned sigmoid head in Eq.~\eqref{eq:controller}.
Estimated local entropy is a control feature, not a guarantee that distant context is unnecessary.

These implementations provide a concrete extension without requiring an N-gram embedding branch.
The count-based result in Table~\ref{tab:signal_necessity} retains the N-gram backbone, so it tests signal substitution rather than trained ordinary-Transformer performance.
The N-gram setting has the practical advantage that the local representation already exists, whereas a replacement source adds its own cost.

\paragraph{\rev{Single-seed pilot on an ordinary Transformer.}}
\rev{We trained both sources on an ordinary 350M Transformer that uses the data, tokenizer, depth, width, and hyperparameters of the 350M N-gram model without its N-gram branch (Table~\ref{tab:dense_pilot}).
The vanilla model reaches $20.21$ PPL.
The controller lowers this to $19.45$ ($-3.8\%$) with the causal-convolution source and to $19.24$ ($-4.8\%$) with the count-based source, which fits N-gram statistics on the training tokens.
On the N-gram backbone, the full method lowers PPL by $7.4\%$.
In this single-seed pilot, the control interface also improves an ordinary backbone, with a smaller gain than on the N-gram backbone, whose certainty source is already part of the model.}

\begin{table}[htbp]
\centering
\color{revisioncolor}
\paperTableStyle
\caption{\textbf{Controller on an ordinary 350M Transformer.} Pilot rows have one seed. N-gram rows are the three-seed 350M results of Table~\ref{tab:scaling}. Change is relative to the backbone of the same block.}
\label{tab:dense_pilot}
\begin{tabular}{llcrr}
\toprule
\tablehead
\textbf{Backbone} & \textbf{Certainty source} & \textbf{Seeds} & \textbf{PPL} & \textbf{Change} \\
\midrule
\tablereference
Ordinary (vanilla) & none & 1 & 20.21 & reference \\
+ controller & causal convolution & 1 & 19.45 & $-3.8\%$ \\
\tablestripe
+ controller & count-based N-gram & 1 & 19.24 & $-4.8\%$ \\
\midrule
\tablereference
N-gram backbone & none & 3 & $19.47\pm0.07$ & reference \\
+ controller (full method) & N-gram certainty & 3 & $18.03\pm0.10$ & $-7.4\%$ \\
\bottomrule
\end{tabular}
\end{table}

An exact uncontrolled comparison explicitly bypasses recall, sets the attention-write multiplier to one, removes the locality penalty, retains only the backbone's causal attention mask, and disables feedback and skipping.
Setting $c_i=0$ alone does not perform these operations.

\subsection{Regularization Details}
\label{sec:appendix_regularization}

\paragraph{Budget regularization.}
The normalized-span penalty is
\begin{equation}\label{eq:loss_budget}
\mathcal{L}_{\mathrm{budget}}=\mathbb{E}_{i,k}
\left[\frac{s_{l,i,k}}{s_{\max,k}}\right].
\end{equation}
It encourages smaller assigned spans, balanced against language-modeling loss.
A span is a control parameter, not the measured average attended distance.
Because $s_{\max,k}$ is learned, the treatment of its denominator is part of the implemented loss and is not interchangeable with a fixed-budget penalty.

\paragraph{Gate regularization.}
We encourage residual writes near a scheduled target:
\begin{equation}\label{eq:loss_gate}
\mathcal{L}_{\mathrm{gate}}=\mathbb{E}_{l,i}
[(g_{l,i}-g_{\mathrm{target}})^2].
\end{equation}
The target is annealed from $0.9$ to $0.5$.
This encourages, but does not guarantee, avoidance of saturated gates.
Neither \textsc{LocalRecall} nor the feedback controller has a separate supervision term.
Their parameters are trained through the total objective in Eq.~\eqref{eq:training_objective}, including auxiliary gradients wherever the computational dependencies permit them.

\subsection{Staged Training Curriculum Details}
\label{sec:appendix_curriculum}

We introduce the attention controls incrementally while retaining the enriched input.
The schedule in Table~\ref{tab:hyperparams} is part of the training configuration.
It is not a proof that the modules cannot interfere.
\begin{enumerate}
\item[\textbf{Stage~0}] \textbf{Warmup.}
The span control uses full context, the distance-bias term is disabled, and attention writes are approximately passthrough.
\textsc{LocalRecall} is active, with $w_{\alpha,l}=b_{\alpha,l}=0$ giving $\alpha_l=\alpha_{\max}/(2l)$ for $l>0$.
This initialization is uniform across certainty values but is not zero injection or an exact unmodified backbone.
The static $c_i$ supplies control before feedback is enabled.
Disabling \textsc{LocalBias} means bypassing its bias term.
Setting $\beta_{1,k}=0$ alone leaves $\mathrm{softplus}(\beta_{0,k})>0$.

\item[\textbf{Stage~1}] \textbf{Depth stabilization.}
Enable \textsc{ResidualGate} and the shared feedback controller.
The feedback initialization is $(w_P,w_I,w_D,w_c,b)=(0.5,0.3,0.5,0.5,0)$.
These nonzero coefficients make all three feedback features available from the first active step, without guaranteeing nonzero loss gradients.

\item[\textbf{Stage~2}] \textbf{Span learning.}
Enable \textsc{SpanCtrl}, anneal $\tau_s$ downward, and increase the span-budget weight.
The soft penalty remains finite at causal positions outside the nominal span.

\item[\textbf{Stage~3}] \textbf{Locality bias.}
Enable the distance-bias term and its certainty modulation.
This follows span learning but does not make the two logit terms independent.

\item[\textbf{Stage~4}] \textbf{Deployment shaping.}
Use the quantized-span configuration in Eq.~\eqref{eq:span_quant}.
Quality and runtime must be evaluated under this deployment setting, since hard windows need not reproduce a finite soft penalty exactly.
\end{enumerate}

\subsection{SpanCtrl: Efficient Implementation and Deployment}
\label{sec:appendix_quantization}

The piecewise-linear mask avoids evaluating a softplus at every score.
A dense implementation nevertheless has quadratic attention cost.
Using finite penalties outside a band does not by itself make their softmax weights zero.

For deployment, spans are quantized to
$\mathcal S=\{256,1\mathrm{k},4\mathrm{k},16\mathrm{k},64\mathrm{k},256\mathrm{k}\}$:
\begin{equation}\label{eq:span_quant}
\hat s_{l,i,k}=\mathrm{Quantize}_{\mathcal S}(s_{l,i,k}).
\end{equation}
The available causal prefix limits the keys that can actually be attended, regardless of the bucket label.
Queries with the same deployment window can be grouped for a compatible attention backend~\citep{dao2022flashattention,dao2023flashattention2}.
Grouping must preserve original positions and causal alignment.
Token-dependent windows and slopes require the corresponding grouping or kernel implementation, rather than a claim that an ordinary fixed-window call directly accepts them.

\paragraph{Approximation boundary.}
Band truncation or hard windows change the soft-mask computation unless omitted keys have exactly zero attention weight.
A distance penalty alone gives no content-independent bound on the discarded mass, since a large content logit can offset that penalty.
If the actually discarded mass is $\eta$ and all value norms are at most $M$, renormalizing the retained weights changes one head's weighted-value output by at most $2M\eta$.
This follows by splitting the original weighted sum into retained and discarded contributions and applying the triangle inequality.
A bound after output projection must also include its operator norm.
This is not a bound on the full network or subsequent controller states.
Measured runtime, not nominal span length, determines an efficiency benefit.

\subsection{LocalBias: Optional Content Alignment Prior}
\label{sec:appendix_content_bias}

An unevaluated extension could add
\begin{equation}\label{eq:bias_content}
\mathrm{bias}^{B,\mathrm{content}}_{i,j,k}
=(W_{b,k}u_i)^\top(W_{b,k}u_j).
\end{equation}
The main experiments use the distance bias, not this extension.

\subsection{Design Rationale for Depth and Sequence Actuators}
\label{sec:appendix_actuator_rationale}

\textsc{ResidualGate} limits the new attention write, while \textsc{LocalRecall} supplies the original enriched state again.
The first operation limits one source of residual-stream change, and the second preserves direct access to an earlier representation.
Neither guarantees semantic information preservation.
Their empirical roles are tested by removing them separately.

The sequence controls similarly have different roles.
\textsc{SpanCtrl} penalizes distance relative to a chosen span, while \textsc{LocalBias} changes the distance preference throughout the causal prefix.
The latter adapts the per-head distance-bias idea of ALiBi~\citep{press2022alibi} to a certainty-conditioned query slope.
Both interact through the same attention distribution.
The feedback controller acts on the control signal rather than directly replacing attention dynamics, distinguishing its role from PIDformer~\citep{pidformer2024}.

\subsection{Weights-Fixed LocalRecall Routing Diagnostic}
\label{sec:appendix_recall_routing}

To distinguish residual propagation from an attention-only use of recall, we switch the destination of the recalled state while holding model weights and probe inputs fixed.
This diagnostic uses a separate character-level Shakespeare model with 32 layers, width 256, eight heads, and 29.5M parameters.
It contains the two depth-axis actuators, not the full framework, and was trained for 1,500 steps with $\alpha_{\max}=0.5$.
It is not the trained 1.3B model used for the depth comparison in Table~\ref{tab:cosine}.

\begin{wraptable}{r}{0.47\textwidth}
\centering
\paperTableStyle
\caption{\textbf{Weights-fixed routing diagnostic}, seed 42. Entries are mean $\cos(h_{l+1},e_0)$ after zero-indexed layer $l$, on eight held-out sequences of 256 characters.}
\label{tab:recall_routing}
\setlength{\tabcolsep}{5pt}
\begin{tabular}{rrr}
\toprule
\tablehead
\textbf{Layer} $l$ & \textbf{Residual base} & \textbf{Attention only} \\
\midrule
0  & 0.8867 & 0.8867 \\
\tablestripe
8  & 0.3298 & 0.1512 \\
20 & 0.0704 & 0.0185 \\
\tablestripe
31 & 0.0248 & 0.0056 \\
\bottomrule
\end{tabular}
\end{wraptable}

Both routes use the recalled state as attention input.
The residual route additionally carries it through the identity branch, as specified in Eq.~\eqref{eq:residual_update}.
Table~\ref{tab:recall_routing} reports the single seed used for the routing illustration.
The first outputs agree because recall is inactive at layer zero.
At the final layer, residual routing gives greater alignment with the enriched input than attention-only routing.
These measurements illustrate that the two routing choices produce different hidden representations under fixed weights.
They do not establish a paper-scale accuracy benefit or quantify the fraction of semantic information carried by either path: cosine alignment is not an additive information decomposition.
Absolute values should not be compared with Table~\ref{tab:cosine}, which uses different trained models and reports states after completed layers.

\subsection{Ablation: Certainty-Conditioned Dense Connections (CCDC)}
\label{sec:appendix_ccdc}

We evaluated a third enrichment candidate, \emph{Certainty-Conditioned Dense Connections} (CCDC), which replaces each layer's input with a certainty-weighted average of all previous layer outputs. For each source layer~$m < l$, CCDC maintains two learnable scalars $(a_{l,m},\, b_{l,m})$ that produce a mixing weight $\sigma(a_{l,m}\, c_i + b_{l,m})$. The current layer's input is then replaced by the weighted combination of all prior layer outputs, conditioned on the local certainty~$c_i$.

CCDC conditions cross-layer mixing on the same certainty signal as the actuators, in contrast to the static aggregation weights of DenseFormer~\citep{pagliardini2024denseformer}. It degraded performance relative to the core framework in every tested configuration (Table~\ref{tab:ccdc_ablation}).

\begin{table}[ht]
\centering
\paperTableStyle
\setlength{\tabcolsep}{4pt}
\caption{\textbf{CCDC ablation} (small model, ${\sim}$350M, 3 seeds). All configurations include the core framework (\textsc{SpanCtrl} + \textsc{LocalBias} + \textsc{ResidualGate}). $\Delta$ is relative to the core. Every CCDC combination has higher PPL than the core, including the combination with recall and feedback. The separate 1.3B cost profile for the core and full framework appears in Table~\ref{tab:core_ablation}.}
\label{tab:ccdc_ablation}
\begin{tabularx}{\linewidth}{Xrr}
\toprule
\tablehead
\textbf{Configuration} & \textbf{PPL} $\downarrow$ & \textbf{$\Delta$ vs.\ core} \\
\midrule
Core framework (baseline) & $18.61 \pm 0.06$ & --- \\
\midrule
+ CCDC & $18.94 \pm 0.11$ & $+0.33$ \\
\tablestripe
+ Predictive-reactive refinement + CCDC & $18.78 \pm 0.10$ & $+0.17$ \\
+ LocalRecall + CCDC & $18.85 \pm 0.12$ & $+0.24$ \\
\tablestripe
+ Predictive-reactive refinement + LocalRecall + CCDC & $18.62 \pm 0.10$ & $+0.01$ \\
\midrule
\tablereference
(Reference) Full framework (no CCDC) & $18.03 \pm 0.10$ & $-0.58$ \\
\bottomrule
\end{tabularx}
\end{table}

\paragraph{Why CCDC may underperform.}
Averaging prior states changes the inputs to all downstream modules and may interfere with their learned representation. This is a possible explanation, not a mechanism isolated by the ablation.

\paragraph{Lesson.}
The result limits the design claim: conditioning an additional component on certainty does not by itself ensure a benefit. CCDC is not part of the reported full framework.
Additional alternative actuator designs are discussed in Appendix~\ref{sec:appendix_alternative_actuators}.

\subsection{Why Shared Predictive-Reactive Weights}
\label{sec:appendix_why_shared_pid}

Sharing the five feedback coefficients across layers limits controller capacity and makes the same mapping operate on each layer's observed statistic.
The running integral and previous proportional value still vary across depth.
The EMA emphasizes recent deviations, while the derivative supplies a change feature.
These features need not be statistically independent or useful in every setting.

Table~\ref{tab:feedback_sharing} compares shared and per-layer feedback coefficients at 350M with all four actuators, including LocalRecall, active.
The shared variant has a lower mean PPL by $0.09$ while using fewer feedback scalars.
This descriptive comparison supports the compact parameterization at this scale, without establishing a statistically resolved advantage or a feedback gain relative to a no-feedback model.

\begin{table}[htbp]
\centering
\paperTableStyle
\caption{\textbf{Feedback parameter sharing at 350M.} PPL is mean $\pm$ standard deviation over three seeds. Counts cover only the feedback coefficients, not the certainty head or actuators. The per-layer variant has $5\times24=120$ feedback scalars.}
\label{tab:feedback_sharing}
\begin{tabular}{lrr}
\toprule
\tablehead
\textbf{Parameterization} & \textbf{Feedback scalars} & \textbf{PPL} $\downarrow$ \\
\midrule
\tablereference
Shared across layers & 5 & $18.03\pm0.10$ \\
Separate per layer & 120 & $18.12\pm0.09$ \\
\bottomrule
\end{tabular}
\end{table}

\paragraph{\rev{Which terms carry the benefit.}}
\rev{Table~\ref{tab:refinement_variants} removes terms of Eqs.~(\ref{eq:integral_main}) and~(\ref{eq:enriched_certainty}) at 350M under the protocol of Appendix~\ref{sec:appendix_static}.
Setting $w_I=w_D=0$ keeps three scalars and costs $0.10$ PPL, about as much as removing refinement entirely ($0.11$), and the current-only and no-refinement models differ by $0.01$.
Keeping either cross-layer term alone ($w_D=0$ or $w_I=0$, four scalars) gives $18.08$ and $18.10$ in one seed each.
With three seeds, we read the two cross-layer terms as one gain of about $0.1$ PPL.
This matches the role described above: the running average and the change term give the controller a short memory of the statistic across layers, and the current value alone carries no measurable benefit.}

\paragraph{\rev{Layerwise hidden-state predictor.}}
\rev{This variant removes the N-gram certainty head and refinement, and sets the certainty for layer $l$ to $\sigma(\mathrm{MLP}(\mathrm{LN}(h_{l})))$, read from the incoming residual state before \textsc{LocalRecall}.
One MLP with the shape of the hidden-projection control in Table~\ref{tab:signal_necessity} ($d$ to 256 to 1, about $0.26$M parameters) is shared across layers and active from the start of training.
In one seed it reaches $18.29$ PPL, between the static hidden projection ($18.38$) and N-gram certainty without refinement ($18.14$).}

\paragraph{\rev{Learned refinement weights.}}
\rev{Table~\ref{tab:feedback_weights} gives the five shared weights in the three 1.3B full-method runs.
The weights on the initial certainty and the current statistic are positive in every seed, and the accumulated and change weights in two of three.
The initial certainty keeps the largest weight, which grows from $0.5$ to $0.82$ during training.
Raw weights are not comparable across inputs, since the change term is pre-scaled by $\gamma=10$, so Appendix~\ref{sec:appendix_learned_params} measures how strongly refinement stays anchored to the initial estimate through rank correlations.}

\begin{table}[htbp]
\centering
\color{revisioncolor}
\paperTableStyle
\caption{\textbf{Learned refinement weights at 1.3B,} mean over the three full-method seeds. A positive $w_P$, $w_I$, or $w_D$ means that a high or rising statistic lowers the next layer's certainty.}
\label{tab:feedback_weights}
\begin{tabular}{llrrr}
\toprule
\tablehead
\textbf{Weight} & \textbf{Input in Eq.~(\ref{eq:enriched_certainty})} & \textbf{Init} & \textbf{Learned} & \textbf{Seeds positive} \\
\midrule
$w_c$ & initial certainty $c_i$ & 0.5 & 0.82 & 3 of 3 \\
\tablestripe
$w_P$ & current statistic $P_l$ & 0.5 & 0.47 & 3 of 3 \\
$w_I$ & accumulated deviation $I_l$ & 0.3 & 0.21 & 2 of 3 \\
\tablestripe
$w_D$ & cross-layer change $D_l$ & 0.5 & 0.34 & 2 of 3 \\
$b$ & bias & 0 & $-0.16$ & n/a \\
\bottomrule
\end{tabular}
\end{table}

The $\tanh$ transform bounds the integral and is differentiable at finite preactivations.
Its derivative approaches zero near saturation, so it does not guarantee nonvanishing gradients.
Likewise, scaling the derivative by $\gamma$ changes its numerical scale but does not establish a gradient-noise threshold or guarantee that optimization uses it.
These are design motivations, not stability theorems.

\subsection{Alternative Actuator Designs}
\label{sec:appendix_alternative_actuators}

Possible extensions include certainty-conditioned first-layer value reuse, inspired by Value Residual Learning~\citep{zhou2025valueresidual}, and replacing softmax with a certainty-dependent sparse activation.
They are not components of the evaluated framework.
We make no performance, runtime, or implementation-completeness claim for them.

\subsection{Mathematical Properties and Limits}
\label{sec:appendix_theory}

The following properties clarify the implemented quantities.
They do not certify the learned certainty as a true context-demand measure.

\subsubsection{Entropy from Logits}
\label{sec:appendix_entropy_identity}

\begin{proposition}[Softmax entropy from logits]\label{prop:entropy}
For finite logits on the allowed support and $w_j=\exp(z_j)/\sum_k\exp(z_k)$,
\[
H(w)=\mathrm{LSE}(z)-\sum_jw_jz_j.
\]
\end{proposition}
\begin{proof}
Substitute $\log w_j=z_j-\mathrm{LSE}(z)$ into $-\sum_jw_j\log w_j$ and use $\sum_jw_j=1$.
Masked positions are excluded from the sum.
\end{proof}

Exact entropy requires the weighted-logit term in addition to LSE.
The default LSE statistic omits it and is not an entropy identity.
Adding a row constant $a$ preserves $w$ and $H(w)$ but adds $a$ to LSE.
Even uniform attention does not make the two quantities equal unless the expected logit is zero.
For a causal row with $i+1>1$ keys, $H(w)/\log(i+1)\in[0,1]$.
For one key, we define normalized entropy to be zero.
These bounds do not apply to normalized LSE.
Moreover, entropy measures concentration, not attended distance or successful retrieval.
A distribution concentrated on a distant key has low entropy.

\subsubsection{Predictive-Reactive Controller Boundedness}
\label{sec:appendix_pid_bounded}

\begin{proposition}[Bounded output and integral]\label{prop:bounded}
For finite logits and parameters and $I_{\max}>0$, the controller has
$c'_{l,i}\in(0,1)$ and $|I_l(i)|<I_{\max}$.
For the exact-entropy variant additionally $P_l(i)\in[0,1]$ and
$|D_l(i)|\leq|\gamma|$, assuming $P_{-1}(i)\in[0,1]$.
\end{proposition}
\begin{proof}
The sigmoid and scaled $\tanh$ have the stated ranges at finite arguments.
The remaining bounds follow from normalized entropy and its difference at adjacent layers.
\end{proof}

Finite LSE inputs still give bounded controller outputs and integral state, but the proportional and derivative statistics have no universal normalized range.
Output boundedness does not establish convergence, absence of oscillation, or useful control.
Numerical overflow and implementation precision require separate checks.

\subsubsection{Gradient Paths and Initialization}
\label{sec:appendix_gradient_flow}

For an occurrence of the shared coefficient $w_P$, the local derivative is
$\partial c'_{l,i}/\partial w_P=-\sigma'(a_{l,i})P_l(i)$,
where $a_{l,i}$ is the sigmoid preactivation.
Backpropagation sums contributions across the shared occurrences:
\begin{equation}\label{eq:grad_wp}
\frac{\partial\mathcal L}{\partial w_P}
=-\sum_{l,i}\frac{\partial\mathcal L}{\partial c'_{l,i}}
\sigma'(a_{l,i})P_l(i).
\end{equation}
The adjoints incorporate downstream dependencies.
Nonzero local derivatives do not guarantee a nonzero total gradient: upstream derivatives may vanish, terms can cancel, and nonlinearities can saturate.
The same qualification applies to the integral and derivative weights.
At zero recall-head initialization, $\alpha_l=\alpha_{\max}/(2l)$ and
$\partial\alpha_l/\partial w_{\alpha,l}=\hat c_{l,i}\alpha_{\max}/(4l)$.
This establishes a differentiable control path, not a guaranteed learning outcome.

\subsubsection{Distinct Insertion Points, Interacting Effects}
\label{sec:appendix_nonconflict_proof}
\label{prop:nonconflict}

The four actuators define separate forward variables in the pipeline, but their effects are not orthogonal.
Span and bias penalties can reinforce or offset one another in logits.
Recall changes attention content as well as the residual base, and the norm-aware gate depends on the resulting attention output.
Feedback couples these effects to later layers.
There is therefore no general non-interference or joint-training-stability guarantee.

\subsubsection{A Simplified View of Embedding Dilution}
\label{sec:appendix_decay_model}

Without recall, a residual stream can be written as
$h_l=e_0+\sum_{m<l}\Delta_m$.
The ratio
\begin{equation}\label{eq:embedding_fraction}
\rho_l=\frac{\|e_0\|}{\|h_l\|}
\end{equation}
is a relative norm diagnostic, not an identifiable fraction of semantic information.
Under the additional illustrative assumption $\|h_l\|\approx\|e_0\|+l\bar\delta$ with $\bar\delta>0$, this ratio decays as $O(1/l)$.
The assumption is not implied by residual addition.

The recall schedule bounds each injected coefficient by $\alpha_{\max}/l$.
The sum of these direct coefficients grows at most as
$\alpha_{\max}\sum_{l=1}^{L-1}1/l=O(\alpha_{\max}\log L)$, compared with $O(L)$ for a fixed positive coefficient.
This explains a depth-decaying design choice without claiming that it guarantees retained information or that constant recall must fail.
Cosine similarity measures alignment and is not an additive accounting of information transported along the residual path.

\subsubsection{Descriptive Factorial Interaction}
\label{sec:appendix_synergy_def}

For a specified metric $M$ where lower is better, define a core model, that core plus recall, that core plus feedback, and the joint model.
Let each $\Delta$ be its change relative to the core.
\begin{definition}[Metric-specific interaction]\label{def:synergy}
The interaction is
\begin{equation}\label{eq:synergy}
S=\Delta_{\mathrm{LocalRecall}}+\Delta_{\mathrm{PR}}-\Delta_{\mathrm{Both}}.
\end{equation}
A positive value means that the joint metric improvement exceeds the additive prediction.
\end{definition}
The conclusion depends on the metric scale, since perplexity and NLL are nonlinearly related.
A nonzero interaction alone does not identify a feedback mechanism or establish that static alternatives would be additive.
An empirical interaction claim requires matched four-way results and uncertainty computed over the same experimental units.

\subsubsection{Relation to Prior Residual Scaling}
\label{sec:appendix_gate_generalization}

ReZero~\citep{bachlechner2021rezero} uses a trainable scalar initialized at zero.
Our bounded sigmoid gate can approach zero when $g_{\min}=0$, but an infinite negative bias would have a vanishing derivative and would not reproduce ReZero's training dynamics.
LayerScale~\citep{touvron2021going} uses per-channel scaling, whereas our gate is a scalar per token.
Setting $\lambda_{r,l}=\lambda_{c,l}=0$ yields a static per-layer scalar gate, not general per-channel LayerScale.
Embedding amplification~\citep{longcat2025} changes the input scale, while \textsc{ResidualGate} changes the attention write.
These are related design choices, not strict containment results.

Finally, $c_i=0$ alone does not recover the unmodified Transformer.
Recall may remain positive, the softplus locality slope need not vanish, the write gate need not equal one, and the maximum span may remain restricted.
A backbone comparison instead disables the corresponding actuator operations explicitly.

\subsection{Causal Intervention on the Certainty Signal}
\label{sec:appendix_causal_intervention}

The signal-necessity experiment in the main paper (\S\ref{sec:exp_signal}) replaces the certainty signal at training time and compares downstream perplexity.
A stronger test asks whether the certainty signal supports an intervention-level steering interpretation at inference time.
We run two complementary interventions on a trained full-framework model at 1.3B.
Both interventions operate at inference only and require no additional training.

\paragraph{Intervention 1, replacement of the native signal.}
This intervention swaps the native certainty with four counterfactual variants during inference on a held-out evaluation set.
Each counterfactual isolates a distinct property of the signal.
Shuffled certainty permutes the native $c$ values across positions within each sequence while preserving the marginal distribution.
Inverted certainty uses $1-c$, reversing the ordering and transforming the mean from $\mu$ to $1-\mu$ while preserving the variance.
Random matched-stats certainty samples independent values with the same mean and variance as the native signal.
Hidden-state projection substitutes the learned comparison signal described in Appendix~\ref{sec:appendix_signal_four_scale}.
Table~\ref{tab:causal_replacement} reports the resulting perplexities. The trained replacement in Table~\ref{tab:signal_necessity} is a separate experiment from substituting its signal at inference.

\begin{table}[ht]
\centering
\paperTableStyle
\caption{\textbf{Inference-time signal replacement} at 1.3B. The native row gives the three-seed full-model reference, while intervention rows are point estimates. We report absolute PPL rather than mixing deltas against a single-run reference with a multi-seed mean.}
\label{tab:causal_replacement}
\begin{tabular}{lr}
\toprule
\tablehead
\textbf{Controller signal} & \textbf{PPL} $\downarrow$ \\
\midrule
\tablereference
Native N-gram certainty     & $12.75 \pm 0.06$ \\
\midrule
Shuffled (within sequence)  & 13.12 \\
\tablestripe
Inverted ($1 - c$)          & 13.41 \\
Random matched-stats        & 13.29 \\
\tablestripe
Hidden-state projection     & 12.99 \\
\bottomrule
\end{tabular}
\end{table}

\paragraph{Interpretation of replacement.}
All reported replacements have higher PPL than the native reference.
This is consistent with dependence on the trained signal, but a replacement can also move the controller outside its training distribution.
It therefore does not by itself identify which semantic information the signal represents.

\paragraph{Intervention 2, additive perturbation sweep.}
A second intervention adds a small scalar $\Delta \in \{-0.4, -0.2, +0.2, +0.4\}$ to the native certainty at a random $20\%$ subset of positions, repeated across three independent mask draws.
The sweep measures dose-response slopes rather than total degradation.
For each $\Delta$ we record the change in average span, residual write magnitude, LocalRecall injection norm, skip rate, and per-position NLL.
\textsc{LocalBias} is omitted from this sweep because its attention-weight-versus-distance diagnostic requires a separate per-query regression.
Slopes with the predicted sign support directional steering.
Matched controls include a random-sign perturbation of the same magnitude and a Gaussian noise condition with matched standard deviation.

\begin{table}[ht]
\centering
\paperTableStyle
\setlength{\tabcolsep}{4pt}
\caption{\textbf{Dose-response slopes} from the perturbation sweep at 1.3B. Slopes are reported per unit change in $\Delta$, averaged across sequences, layers, and three mask draws.}
\label{tab:causal_slopes}
\begin{tabularx}{\linewidth}{Xrrrrr}
\toprule
\tablehead
\textbf{Perturbation condition} & \textbf{Span} & \textbf{Write} & \textbf{Recall} & \textbf{Skip rate} & \textbf{NLL} \\
\midrule
\tablereference
Native certainty $+\Delta$            & -178.4 & -0.124 & +0.087 & +0.041 & -0.029 \\
Random-sign perturbation              & +2.1 & +0.009 & -0.012 & -0.003 & +0.004 \\
\tablestripe
Magnitude-matched Gaussian noise      & -4.7 & -0.018 & +0.011 & +0.007 & -0.006 \\
\bottomrule
\end{tabularx}
\end{table}

\paragraph{Reading the two interventions together.}
Replacement degrades the operating point and reveals whether the native signal is load-bearing.
Perturbation measures whether the operating point moves in the predicted direction when the signal changes by a known amount.
These interventions show that changing the controller input changes computation and quality in the evaluated model. They do not establish that the signal is a calibrated measure of context demand, or that every learned response is beneficial.

\subsection{Leave-One-Out Actuator Ablation}
\label{sec:appendix_loo}

The additive ablation (Appendix~\ref{sec:appendix_additive_ablation}, Table~\ref{tab:core_ablation}) adds one module at a time and reports cumulative gains.
A complementary view asks whether any module can be removed without loss.
We perform this leave-one-out study at 350M on three random seeds.
Each removal targets a specific diagnostic failure mode predicted by the framework's design.

\paragraph{Setup.}
Five variants are trained, each omitting one module from the full framework.
All other hyperparameters match the full-framework run exactly.
Seeds, token budgets, learning-rate schedules, and the staged curriculum are held constant.
The full framework serves as the reference.

\paragraph{Predicted diagnostic regression per removal.}
Each removed module should reintroduce a quantifiable regression in an observable other than perplexity.
Removing \textsc{ResidualGate} should reinflate the layer-1 norm ratio toward the baseline $10\times$.
Removing LocalRecall should depress the deep-layer cosine similarity between hidden states and the embedding.
Removing \textsc{SpanCtrl} should flatten the per-position span distribution and raise attention entropy on locally predictable positions.
Removing \textsc{LocalBias} should reduce the slope of attention weight against causal distance.
Removing the predictive-reactive controller should freeze the certainty signal at its pre-attention value, erasing depth-wise adaptation.

\paragraph{Reporting.}
Table~\ref{tab:loo_full} reports perplexity and the paired $t$-test against the full framework. The depth-preservation diagnostics are reported separately in Appendix~\ref{sec:appendix_depth_preservation}.
A removal that increases perplexity establishes a contribution under the matched training protocol. Mechanism interpretation additionally depends on the targeted diagnostic.
A removal that barely changes perplexity would indicate redundancy and motivate a follow-up design simplification.

\begin{table}[ht]
\centering
\paperTableStyle
\setlength{\tabcolsep}{5pt}
\caption{\textbf{Leave-one-out ablation} at 350M with three seeds. Each row removes one component. PPL is mean $\pm$ standard deviation, with the paired difference and reported nominal $p$-value against the full framework.}
\label{tab:loo_full}
\begin{tabular}{lrr}
\toprule
\tablehead
\textbf{Variant} & \textbf{PPL} $\downarrow$ & \textbf{$\Delta$ PPL ($p$)} \\
\midrule
\tablereference
Full framework & $18.03 \pm 0.10$ & Reference \\
\midrule
$-$\textsc{ResidualGate}       & $18.42 \pm 0.09$ & $+0.39$ ($p<0.01$) \\
\tablestripe
$-$LocalRecall                     & $18.31 \pm 0.08$ & $+0.28$ ($p<0.05$) \\
$-$\textsc{SpanCtrl}        & $18.24 \pm 0.07$ & $+0.21$ ($p<0.05$) \\
\tablestripe
$-$\textsc{LocalBias}       & $18.19 \pm 0.06$ & $+0.16$ ($p<0.05$) \\
$-$Predictive-reactive refinement           & $18.14 \pm 0.09$ & $+0.11$ ($p=0.07$) \\
\bottomrule
\end{tabular}
\end{table}

\subsection{\texorpdfstring{\rev{Token-Independent Controls}}{Token-Independent Controls}}
\label{sec:appendix_static}

\rev{Table~\ref{tab:static_controls} asks how much of the gain requires per-token certainty.
All arms reuse the 350M protocol: the same 20B tokens and data order, optimizer, schedule, curriculum, and auxiliary losses, seeds paired with the full-method runs, and the scorer of Table~\ref{tab:signal_necessity}.
In every arm, the N-gram branch still feeds the input, and \textsc{ResidualGate} keeps its norm-ratio term in Eq.~\eqref{eq:gate}, so only its certainty input becomes constant.
Single-seed differences are taken against the three-seed mean of the reference row and are descriptive.}

\paragraph{\rev{Arms.}}
\rev{The static sequence control replaces $\hat c_{l,i}$ in \textsc{SpanCtrl} (Eq.~\eqref{eq:sequence_controls}) with $\sigma(\kappa_{l,k})$, one learned constant per layer and head initialized at $\kappa_{l,k}=0$, so it starts at $0.5$, and keeps the learned maximum span and the span-budget loss.
\textsc{LocalBias} drops its certainty term ($\beta_{1,k}=0$), so its slope is a learned constant per layer and head.
\textsc{ResidualGate}, \textsc{LocalRecall}, and refinement are unchanged.
The static depth control is the mirror image: \textsc{ResidualGate} and \textsc{LocalRecall} read a learned constant per layer, while \textsc{SpanCtrl} and \textsc{LocalBias} keep per-token certainty.
The static control for all four actuators removes the certainty head, and every actuator in layer $l$ reads $\sigma(\kappa_l)$, one learned scalar initialized at zero.
Refinement is off in this arm, since no signal remains to refine.
The separate-signal arm keeps the certainty features ($\mathrm{LN}$ and $W_u$ in Eq.~\eqref{eq:controller}) and gives each actuator its own readout, initialized like the original, so the four signals share features and differ only in their readouts.
It also runs without refinement, which updates a single signal, and is compared with the full method without refinement.}

\paragraph{\rev{Decomposition of the gain.}}
\rev{Of the $1.44$ PPL gain over the backbone ($19.47$), $0.98$ ($68\%$) remains with learned constants in all four actuators ($18.49$), $0.35$ ($24\%$) comes from reading per-token certainty ($18.14$), and $0.11$ ($8\%$) from refinement ($18.03$).
Removing a single actuator costs between $0.16$ and $0.39$ (Table~\ref{tab:loo}), so the certainty step is comparable to removing the largest actuator.
It reflects what the signal encodes: the matched random signal ($18.99$, with refinement) is worse than the constants.
On the sequence side, constant span and slope cost $0.24$, close to removing \textsc{SpanCtrl} ($0.21$) or \textsc{LocalBias} ($0.16$), so most of the sequence-side benefit needs per-token certainty.
On the depth side, constants cost $0.19$ in one seed, against $0.39$ and $0.28$ for removing \textsc{ResidualGate} or \textsc{LocalRecall}, so constants keep more of the depth-side benefit.
Learned constants in all four actuators, with no certainty head or refinement, therefore give a simpler configuration that keeps about two thirds of the 350M gain.
Every arm keeps the staged curriculum and the two auxiliary penalties, whose local sensitivity is reported in Table~\ref{tab:sensitivity}.}

\subsection{Matched Random-Skip Control}
\label{sec:appendix_random_skip}

The main paper reports a $10.7\%$ inference wall-clock speedup with a $0.16$ PPL increase at the selected certainty-driven skipping point (\S\ref{sec:exp_enrichment}).
We compare certainty-driven routing with policies that do not use learned certainty.

\paragraph{Setup.}
We fix the comparison point by matching the average number of skipped layers per token across policies.
At threshold $\tau_{\mathrm{skip}}=0.80$ the native policy skips $2.1$ layers per token on average.
The three matched controls produce the same average under different routing rules and run on the same 1.3B checkpoint.
Random skip draws independent layer-index masks at each position with skip probability $2.1 / 32$.
Position-based skip uses a position-dependent routing pattern calibrated to the same average number of skipped layers.
Frequency-based skip routes tokens by unigram-frequency decile, skipping whole layers for high-frequency tokens until the average matches the native policy.

\paragraph{Metrics.}
Each policy is evaluated on the same held-out split used in the main paper.
We report average skipped layers, wall-clock speedup measured on the 8$\times$A100 node, and $\Delta$PPL relative to the unskipped full framework.
A policy that matches the native speedup at the same average skipped-layer count yet shows materially larger $\Delta$PPL would indicate that the certainty signal carries routing information absent from naive policies.

\begin{table}[ht]
\centering
\paperTableStyle
\setlength{\tabcolsep}{4pt}
\caption{\textbf{Matched skipping controls} at 1.3B. All policies are calibrated to the same average number of skipped layers per token.}
\label{tab:random_skip}
\begin{tabularx}{\linewidth}{Xrrrc}
\toprule
\tablehead
\textbf{Policy} & \shortstack{\textbf{Avg.}\\\textbf{skip}} & \textbf{Speedup} & \textbf{$\Delta$PPL} & \shortstack{\textbf{Per-token}\\\textbf{signal}} \\
\midrule
\tablereference
Native certainty ($\tau_{\mathrm{skip}}=0.80$)  & 2.1 & $10.7\%$ & $+0.16$ & Yes \\
Random skip (matched)             & 2.1 & 10.7\%   & $+0.41$ & No  \\
\tablestripe
Position-based skip (matched)     & 2.1 & 10.6\%   & $+0.39$ & No  \\
Frequency-based skip (matched)    & 2.1 & 10.8\%   & $+0.27$ & Partial \\
\bottomrule
\end{tabularx}
\end{table}

\paragraph{Interpretation.}
At this matched operating point, random, position-based, and frequency-based controls have larger PPL increases than certainty-driven routing.
This is evidence for the value of the learned routing signal at the evaluated budget.
It does not establish a random-skip performance curve at unmeasured thresholds.

\subsection{Composition with Block Attention Residuals}
\label{sec:appendix_composition}

A reasonable concern is whether Context-Demand-Aware Transformer Control overlaps with depth-aggregation residual methods.
Block Attention Residuals~\citep{attnres2026} uses learned pseudo-queries to combine representations of completed blocks with the current block's accumulated state.
Our framework contains two modules that also address depth-wise dilution.
\textsc{ResidualGate} gates the per-layer residual write by conditioning on the runtime norm ratio and the N-gram certainty.
LocalRecall re-injects the original embedding into the hidden state at each layer with a certainty-modulated rate.
These two modules overlap with Block AttnRes in their depth-side role.
Our sequence-axis modules (\textsc{SpanCtrl}, \textsc{LocalBias}) and predictive-reactive feedback controller modify attention allocation instead.
The composition experiment tests whether sequence control and feedback remain useful on top of the depth-aggregation baseline.

\paragraph{Composition protocol.}
Block AttnRes forms sublayer inputs by softmax-weighted aggregation of earlier block representations and the accumulated state within the current block.
This grouped aggregation is distinct from Full AttnRes, which retains individual prior layer outputs.
The composed configuration keeps Block AttnRes in the residual pathway and adds only the sequence-axis modules and the predictive-reactive controller on top.
\textsc{ResidualGate} and LocalRecall remain disabled in this configuration to avoid confounding the test with depth-axis overlap.
\textsc{SpanCtrl} and \textsc{LocalBias} operate on the attention logits.
The predictive-reactive controller uses the same default attention-statistic feedback as the standalone framework.

\paragraph{Setup.}
We train four 1.3B models on the same 50B-token FineWeb-Edu budget under identical hyperparameters.
The baseline is the N-gram Transformer.
Block AttnRes alone serves as the reference for depth aggregation.
Context-Demand-Aware Transformer Control alone serves as the reference for our framework.
The composition is Block AttnRes plus our sequence-axis modules and predictive-reactive controller, with \textsc{ResidualGate} and LocalRecall disabled.
Every other setting matches the main comparison table.

\paragraph{Comparison.}
The partial composition tests compatibility with another depth-aggregation design while omitting our two depth-side actuators.
It does not establish that the mechanisms are independent or would combine successfully in every architecture.

\begin{table}[ht]
\centering
\paperTableStyle
\setlength{\tabcolsep}{4pt}
\caption{\textbf{Composition with Block Attention Residuals} at 1.3B (32L, single seed, 50B tokens). The added components are sequence control and feedback, with our two depth-side actuators disabled. PPL reductions and downstream changes are relative to the N-gram baseline. Single-run PPL values are distinct from the three-seed means in Table~\ref{tab:comparison}.}
\label{tab:composition_attnres}
\begin{tabularx}{\linewidth}{Xrrr}
\toprule
\tablehead
\textbf{Configuration} & \textbf{PPL} $\downarrow$ & \shortstack{\textbf{PPL reduction}\\\textbf{(\%)}} & \shortstack{\textbf{$+\Delta$ Avg.}\\\textbf{downstream}} \\
\midrule
N-gram baseline                                       & 13.79 & Reference & Reference \\
\tablestripe
$+$ Block AttnRes                                     & 13.18 & $4.42$    & $+1.7$ \\
\tablereference
$+$ Context-Demand-Aware Transformer Control (ours)                     & 12.74 & $7.61$    & $+2.8$ \\
\midrule
$+$ Block AttnRes, sequence-axis and refinement only & 12.65 & $8.27$    & $+2.6$ \\
\bottomrule
\end{tabularx}
\end{table}

\noindent
This single-seed composition is an exploratory compatibility check rather than the primary method.
It replaces our depth-axis modules with an external depth-aggregation baseline and tests whether the sequence-axis and feedback components remain useful on top of it.
The result ($12.65$ vs.\ $13.18$ for Block AttnRes alone) supports an additional contribution from sequence control and feedback in this single-seed configuration, without establishing architectural independence.
The main paper reports Context-Demand-Aware Transformer Control as the self-contained framework. This composition provides one evaluated compatibility example for its sequence-axis components.

\subsection{Exact Entropy versus LSE Proxy Quality}
\label{sec:appendix_entropy_proxy}

The main paper uses the LSE-based statistic for the full-framework overhead numbers (\S\ref{sec:exp_enrichment}), while Appendix~\ref{sec:appendix_cost} reports the cost of exact softmax entropy separately.
Choosing the proxy as the default configuration requires evidence that the quality gap is small enough to justify the overhead savings.
We report a direct paired comparison at 1.3B.

\paragraph{Setup.}
Two 1.3B models are trained end to end under identical hyperparameters and training data.
The exact-entropy variant uses the closed-form identity $H = \mathrm{LSE}(\mathbf{z}) - \mathbb{E}_w[\mathbf{z}]$ proved in Appendix~\ref{sec:appendix_entropy_identity}.
The proxy variant uses $\mathrm{LSE}(\mathbf{z})$ alone, divided by the same per-position denominator. This quantity is not constrained to $[0,1]$ and is not invariant to row-constant logit shifts.
Both variants use the same cross-layer parameter sharing, learning-rate schedule, and staged curriculum. Their parameter values are learned separately.

\paragraph{Metrics.}
Comparison covers evaluation perplexity, average downstream accuracy across the six benchmarks in Table~\ref{tab:comparison}, training throughput, and inference throughput.

\begin{table}[ht]
\centering
\paperTableStyle
\caption{\textbf{Exact entropy versus LSE proxy} at 1.3B, single seed. Throughput is relative to the N-gram baseline on an 8$\times$A100 node.}
\label{tab:entropy_proxy}
\begin{tabular}{lrrrr}
\toprule
\tablehead
\textbf{Configuration} & \textbf{PPL} $\downarrow$ & \shortstack{\textbf{Avg.}\\\textbf{downstream}} & \shortstack{\textbf{Train}\\\textbf{throughput}} & \shortstack{\textbf{Inference}\\\textbf{throughput}} \\
\midrule
Exact entropy (full framework) & 12.71 & 54.9 & $0.950\times$ & $0.961\times$ \\
\tablereference
LSE proxy (full framework)     & 12.74 & 54.7 & $0.969\times$ & $0.976\times$ \\
\bottomrule
\end{tabular}
\end{table}

\paragraph{Observed tradeoff.}
The exact-entropy variant has $0.03$ lower PPL in this single-seed comparison, while the proxy has higher throughput.
The default results use the proxy consistently. This descriptive comparison does not establish statistical equivalence or make the proxy an entropy estimator.

\subsection{Training Curriculum and Module Hyperparameters}
\label{sec:appendix_hyperparams}

Table~\ref{tab:hyperparams} collects all module-specific hyperparameters and curriculum stage boundaries.
Each scale has a column, and the Notes column describes parameter roles and schedules.

\begin{table}[ht]
\centering
\paperTableStyle
\setlength{\tabcolsep}{3pt}
\caption{\textbf{Module hyperparameters and training curriculum.} A value spanning the four scale columns applies to all scales. Stage boundaries are expressed as a percentage of total training steps.}
\label{tab:hyperparams}
\begin{tabularx}{\linewidth}{lrrrrX}
\toprule
\tablehead
\textbf{Hyperparameter} & \textbf{350M} & \textbf{1.3B} & \textbf{2.8B} & \textbf{3.93B} & \textbf{Notes} \\
\midrule
\tablestripe
\multicolumn{6}{l}{\textbf{Certainty signal}} \\
$d_u$ (projection dim.) & 64 & 128 & 128 & 128 & $d_u \ll d$ \\
\midrule
\tablestripe
\multicolumn{6}{l}{\textbf{ResidualGate}} \\
$g_{\min}$ & \multicolumn{4}{c}{0.05} & Fixed floor \\
$\theta_l$ init & \multicolumn{4}{c}{3.0} & Gate also depends on $r$ and $\hat c$ \\
$\lambda_{r,l}$ init & \multicolumn{4}{c}{0.5} & Learnable, per layer \\
$\lambda_{c,l}$ init & \multicolumn{4}{c}{0.5} & Learnable, per layer \\
\midrule
\tablestripe
\multicolumn{6}{l}{\textbf{LocalRecall}} \\
$\alpha_{\max}$ & \multicolumn{4}{c}{0.3} & Global cap \\
$w_{\alpha,l}$ init & \multicolumn{4}{c}{0.0} & Uniform across certainty at init \\
$b_{\alpha,l}$ init & \multicolumn{4}{c}{0.0} & Positive recall for $l>0$ \\
\midrule
\tablestripe
\multicolumn{6}{l}{\textbf{SpanCtrl}} \\
$s_{\min}$ & 32 & 64 & 64 & 64 & Shared minimum span \\
$s_{\max,k}$ init & \multicolumn{4}{c}{2048} & Per-head, learnable \\
$\tau_s$ (initial $\to$ final) & \multicolumn{4}{c}{$5.0 \to 0.5$} & Annealed in Stage~2 \\
$\lambda_{\mathrm{budget}}$ (init $\to$ final) & \multicolumn{4}{c}{$0.001 \to 0.01$} & Annealed in Stage~2 \\
\midrule
\tablestripe
\multicolumn{6}{l}{\textbf{LocalBias}} \\
$\beta_{0,k}$ init & \multicolumn{4}{c}{0.5} & Per-head, learnable \\
$\beta_{1,k}$ init & \multicolumn{4}{c}{0.0} & Gradually enabled in Stage~3 \\
\midrule
\tablestripe
\multicolumn{6}{l}{\textbf{Predictive-reactive controller}} \\
$P_{\mathrm{target}}$ & \multicolumn{4}{c}{0.5} & Fixed setpoint \\
$\alpha$ (EMA decay) & \multicolumn{4}{c}{0.3} & Emphasizes recent layers \\
$I_{\max}$ & \multicolumn{4}{c}{1.0} & Integral bound \\
$\gamma$ (D pre-scale) & \multicolumn{4}{c}{10.0} & Derivative feature scale \\
$(w_P, w_I, w_D, w_c, b)$ init & \multicolumn{4}{c}{$(0.5,\; 0.3,\; 0.5,\; 0.5,\; 0)$} & Staggered, shared across layers \\
\midrule
\tablestripe
\multicolumn{6}{l}{\textbf{Gate regularization}} \\
$\lambda_{\mathrm{gate}}$ & \multicolumn{4}{c}{0.01} & \\
$g_{\mathrm{target}}$ (init $\to$ final) & \multicolumn{4}{c}{$0.9 \to 0.5$} & Annealed over training \\
\midrule
\tablestripe
\multicolumn{6}{l}{\textbf{Staged curriculum (as \% of total steps)}} \\
Stage~0 (warmup) & \multicolumn{4}{c}{$0$ to $10\%$} & LocalRecall active, staged attention controls \\
Stage~1 (depth stabilization) & \multicolumn{4}{c}{$10$ to $25\%$} & +ResidualGate, +predictive-reactive refinement \\
Stage~2 (span learning) & \multicolumn{4}{c}{$25$ to $50\%$} & +SpanCtrl with $\tau_s$ anneal \\
Stage~3 (alignment prior) & \multicolumn{4}{c}{$50$ to $80\%$} & +LocalBias \\
Stage~4 (deployment shaping) & \multicolumn{4}{c}{$80$ to $100\%$} & Span quantization \\
\midrule
\tablestripe
\multicolumn{6}{l}{\textbf{Layer skipping (inference only)}} \\
$\tau_{\mathrm{skip}}$ sweep & \multicolumn{4}{c}{$\{0.60,\; 0.70,\; 0.80,\; 0.90\}$} & Evaluated point: $\tau_{\mathrm{skip}}=0.80$ \\
\bottomrule
\end{tabularx}
\end{table}

%% file: figures/fig_layer_block.tex
\begin{figure}[t]
\centering
\begin{tikzpicture}[
  font=\scriptsize, >={Latex[length=3pt,width=2.4pt]},
  blk/.style={draw=black!55, line width=0.55pt, rounded corners=2pt, minimum height=5.5mm, inner sep=2pt, align=center},
  std/.style={blk, fill=tablestripebg},
  dep/.style={blk, fill=depthaccent!10, draw=depthaccent!80},
  seq/.style={blk, fill=sequenceaccent!9, draw=sequenceaccent!80},
  ctl/.style={blk, fill=feedbackaccent!10, draw=feedbackaccent!80},
  ngr/.style={blk, fill=inputaccent!10, draw=inputaccent!80},
  opt/.style={blk, dashed, draw=black!60},
  op/.style={draw, circle, inner sep=0pt, minimum size=3.8mm, fill=white},
  res/.style={->, line width=0.9pt},
  cb/.style={->, draw=feedbackaccent, line width=0.7pt},
  eb/.style={->, draw=inputaccent, line width=0.7pt, densely dashed},
  note/.style={text=black!65, inner sep=1pt},
]
\node[std] (tok)  at (1.00,3.75) {tokens $x_{0:T-1}$};
\node[std] (etok) at (0.25,2.85) {$E_{\mathrm{tok}}[x_i]$};
\node[ngr] (eng)  at (1.70,2.85) {N-gram emb.\\$e^{\mathrm{ng}}_i$};
\node[std] (comb) at (0.25,1.95) {backbone\\input};
\node[std] (e0)   at (0.25,1.05) {$e_{0,i}$};
\node[ngr] (cert) at (1.70,1.05) {certainty\\head $\to c_i$};
\coordinate (stemsplit) at (1.00,3.40);
\draw (tok.south) -- (stemsplit);
\draw[->] (stemsplit) -| (etok.north);
\draw[->] (stemsplit) -| (eng.north);
\draw[->] (etok) -- (comb);
\draw[->] ([xshift=-3mm]eng.south) |- (comb.east);
\draw[->] (comb) -- (e0);
\draw[->] (eng.south) ++(0.25,0) -- ([xshift=2.5mm]cert.north);
\node[note, font=\scriptsize\itshape] at (1.0,-0.05) {computed once};
\draw[black!35, dashed, rounded corners=3pt] (-0.45,-0.75) rectangle (2.45,4.10);
\node[font=\scriptsize\bfseries, fill=white, inner sep=2pt] at (1.0,4.10) {pre-attention input};

\draw[black!45, rounded corners=4pt] (2.70,-0.75) rectangle (13.45,4.55);
\node[font=\footnotesize\bfseries, fill=white, inner sep=2pt] at (8.1,4.55) {one layer $l$ (pre-LN), repeated for $l=0,\dots,L-1$};

\node[std, minimum width=8mm] (hl) at (3.40,2.40) {$h_l$};
\draw[res] (2.85,2.40) -- (hl.west);
\node[op] (rec) at (4.30,2.40) {$+$};
\draw[res] (hl) -- (rec);
\coordinate (xl) at (4.75,2.40);
\draw[res] (rec) -- (xl);
\node[note, above=0pt of xl] {$h'_l$};
\node[std] (ln1)  at (5.18,2.40) {LN};
\draw[res] (xl) -- (ln1);
\node[std] (qkv)  at (5.95,2.40) {QKV\\RoPE};
\draw[->] (ln1) -- (qkv);
\node[std] (lgt)  at (7.62,2.40) {$z{=}QK^{\top}\!/\!\sqrt{d_h}$\\${+}\mathrm{mask}^{D}{+}\mathrm{bias}^{B}$};
\draw[->] (qkv) -- (lgt);
\node[std] (smx)  at (9.45,2.40) {softmax$_{j\le i}$\\${\cdot}V$, $W_O$};
\draw[->] (lgt) -- (smx);
\node[op]  (gm)   at (10.60,2.40) {$\times$};
\draw[->] (smx) -- node[note, above]{$A_l$} (gm);
\node[op]  (ra)   at (10.60,1.30) {$+$};
\draw[->] (gm) -- (ra);
\draw[res] (xl) |- node[note, below, pos=0.75]{identity branch carries $h'_l$ (recalled state) forward} (ra.west);
\node[std] (ln2)  at (11.40,1.30) {LN};
\draw[res] (ra) -- node[note, above]{$y_l$} (ln2);
\node[std] (ffn)  at (12.15,1.30) {FFN};
\draw[->] (ln2) -- (ffn);
\node[op]  (fa)   at (12.90,1.30) {$+$};
\draw[->] (ffn) -- (fa);
\draw[res] (ra.south) -- ++(0,-0.28) -| (fa.south);
\node[std] (hn)   at (12.90,2.40) {$h_{l+1}$};
\draw[res] (fa) -- (hn);

\node[dep] (lr)   at (4.30,3.55) {\textsc{LocalRecall}\\$+\alpha_l(\hat c_{l,i})\,e_{0,i}$};
\node[seq] (sc)   at (6.55,3.55) {\textsc{SpanCtrl}\\$\mathrm{mask}^{D}(\hat c_{l,i})$};
\node[seq] (lb)   at (8.55,3.55) {\textsc{LocalBias}\\$-\beta_{i,k}(\hat c_{l,i})d_{ij}$};
\node[dep] (rg)   at (10.60,3.55) {\textsc{ResidualGate}\\$g_{l,i}(r_{l,i},\hat c_{l,i})$};
\draw[->, line width=0.6pt] (lr) -- (rec);
\draw[->, line width=0.6pt] (sc.south) -- (sc.south |- lgt.north);
\draw[->, line width=0.6pt] ([xshift=-5mm]lb.south) -- ([xshift=-5mm]lb.south |- lgt.north);
\draw[->, line width=0.6pt] (rg) -- (gm);
\node[note, anchor=west] at (10.75,1.85) {norm ratio $r_{l,i}$};
\draw[eb] (e0.south) -- (0.25,0.35) -- (2.60,0.35) |- (lr.west);

\draw[cb] (cert.east) -- (2.52,1.05) |- (10.60,4.20);
\foreach \n in {lr,sc,lb,rg} \draw[cb] (\n.north |- 0,4.20) -- (\n.north);
\node[note, text=feedbackaccent, fill=white] at (5.60,4.20) {$\hat c_{l}$: $c$ at $l{=}0$, else $c'_{l-1}$};

\node[ctl] (ent)  at (7.55,0.25) {$P_l$: head-mean LSE$(z)/\log(i{+}1)$\\(attention log-partition statistic)};
\draw[->, draw=feedbackaccent] (lgt.south) -- (lgt.south |- ent.north);
\node[ctl] (pid)  at (11.00,0.25) {shared feedback\\$c'_l=F(c,P_l,I_l,D_l)$\\five learned scalars};
\draw[->, draw=feedbackaccent] (ent) -- (pid);
\draw[cb] (cert.south) -- (1.70,-0.55) -- node[note, above, text=feedbackaccent]{initial certainty $c$} (11.00,-0.55) -- (pid.south);
\draw[cb] (pid.east) -- (13.25,0.25) -- (13.25,3.30) node[note, text=feedbackaccent, anchor=south east, xshift=1.5mm]{$\hat c_{l+1}{=}c'_l$};

\end{tikzpicture}
\caption{\textbf{Computational path of one controlled layer.}
The N-gram branch, enriched input $e_0$, and initial certainty $c$ are computed once.
All four actuators read the incoming $\hat c_l$.
Purple identifies depth control, teal sequence control, green the local input, and amber feedback.
\textsc{LocalRecall} forms $h'_l$, which feeds both attention and the residual identity branch.
\textsc{ResidualGate} scales the attention write, while the FFN is ungated.
The shared feedback controller reads the attention statistic and initial $c$ to produce the next layer's control.
For the single-key position, $P_l(0)=0$.
Recall is inactive at $l=0$.
The diagram shows full computation, excluding optional inference skipping.}
\label{fig:layer_block}
\end{figure}
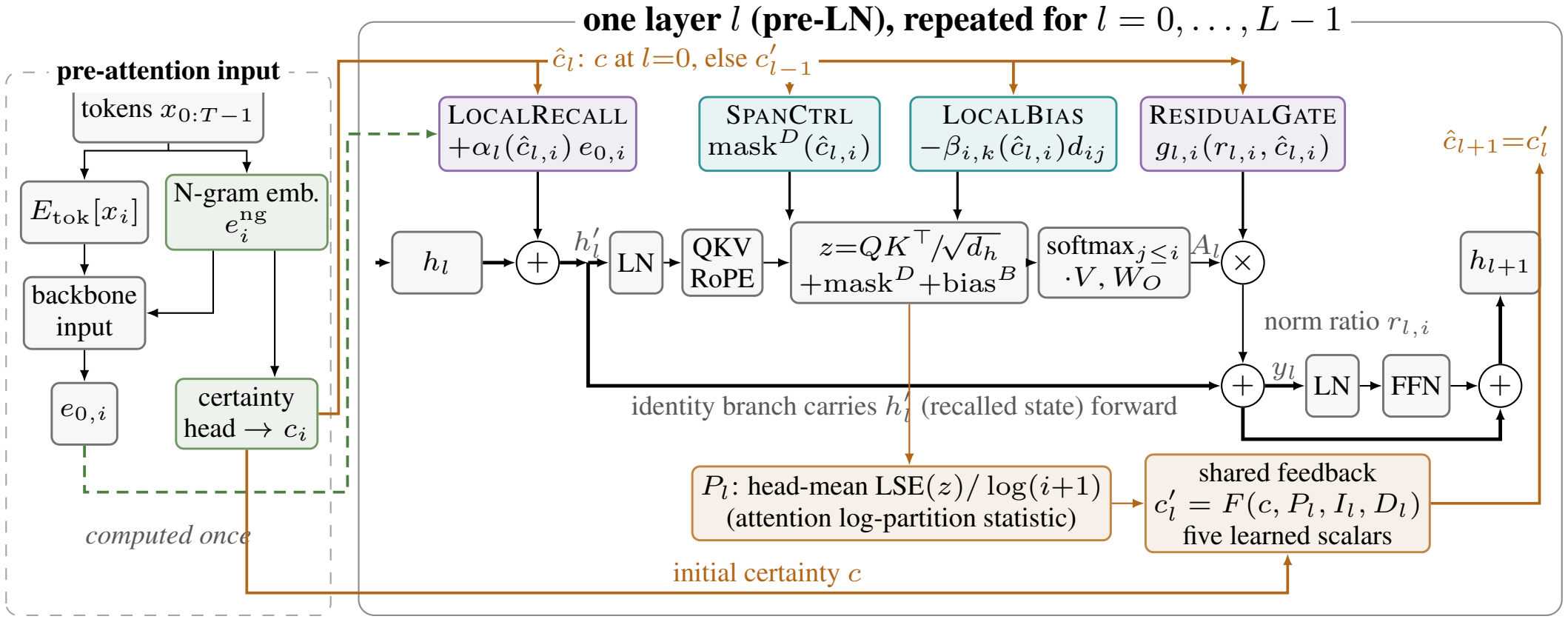

%% file: sections/B_related_work_full.tex
\section{Extended Related Work}
\label{sec:appendix_related_work}

The relevant distinction is what information a controller reads and which computation it changes.
Table~\ref{tab:novelty} summarizes these choices for selected methods.
It is a conceptual comparison, separate from the experimental baseline inventory in Section~\ref{sec:experiments}.
In particular, a predictor can act before the current attention operation while reading a hidden state already mixed by earlier layers.
Our initial signal instead reads the local N-gram branch before the Transformer stack, and its later refinements incorporate attention statistics.

\begin{table}[t]
\centering
\paperTableStyle
\caption{\textbf{Control mechanisms and insertion points.} Learned static parameters do not vary with token content. Descriptions refer to the cited variants, not every member of a method family. Gating an attention output is distinguished from changing its span or logits.}
\label{tab:novelty}
\begin{tabular}{>{\raggedright\arraybackslash}p{0.26\linewidth}>{\raggedright\arraybackslash}p{0.28\linewidth}>{\raggedright\arraybackslash}p{0.36\linewidth}}
\toprule
\tablehead
\textbf{Method} & \textbf{Signal or parameter source} & \textbf{Directly modified computation} \\
\midrule
ReZero / LayerScale~\citep{bachlechner2021rezero,touvron2021going} & Learned static scalar / channel scales & Residual-branch scaling \\
\tablestripe
DeepNorm~\citep{wang2022deepnet} & Architecture-dependent constants & Residual scaling and initialization \\
DenseFormer~\citep{pagliardini2024denseformer} & Learned static depth weights & Aggregation of current and earlier states \\
\tablestripe
MUDDFormer~\citep{xiao2025muddformer} & Token hidden states & Dynamic connections for multiple block-input streams \\
Hyper-Connections~\citep{zhu2025hyperconnections} & Static or hidden-state-dependent mixing & Connections among expanded residual streams \\
\tablestripe
Attention Residuals~\citep{attnres2026} & Learned queries and previous layer outputs & Content-dependent depth aggregation \\
Gated Attention~\citep{qiu2025gatedattention} & Current query's hidden state & Head-specific or elementwise attention-output gates \\
\tablestripe
ALiBi~\citep{press2022alibi} & Fixed head-specific slopes & Distance penalties in attention logits \\
Adaptive Span~\citep{sukhbaatar2019adaptive} & Static head parameters or input-dependent predictor & Effective attention span \\
\tablestripe
Engram~\citep{engram2026} & N-gram memory and current hidden state & Context-gated memory injection \\
LoGo~\citep{pan2026logo} & Layer inputs and routing-budget feedback & Local/global query routing and output fusion \\
\tablestripe
Mixture-of-Depths~\citep{raposo2024mixture} & Hidden-state router & Token participation in Transformer blocks \\
PIDformer~\citep{pidformer2024} & Attention-state error relative to a reference & Feedback correction of attention dynamics \\
\midrule
\tablereference
\textbf{Ours} & Initial N-gram certainty and attention-statistic feedback & Residual write, embedding recall, attention span, and distance bias \\
\bottomrule
\end{tabular}
\end{table}

\subsection{N-gram Representations and Conditional Memory}
\label{sec:rw_ngram}

Increasing embedding capacity is a distinct architectural choice from increasing the depth or width of the Transformer stack.
Over-Tokenized Transformers decouple input and output vocabularies and enrich the input with multi-gram features through Over-Encoding~\citep{huang2025overtokenized}.
SCONE instead constructs contextualized embeddings for frequent N-grams and supports offloading this capacity~\citep{yu2025scone}.
LongCat studies scaling N-gram embedding parameters relative to expert parameters and investigates how the benefit changes with depth~\citep{longcat2025}.
These results motivate studying how an enriched embedding branch can inform subsequent processing.

Engram retrieves hashed N-gram memory and injects it at selected intermediate layers through gates that read the current hidden state~\citep{engram2026}.
Its gate can therefore use context already aggregated by preceding attention layers.
This design shows that N-gram representations can be useful beyond a one-time input addition.
Our focus is an initial embedding-derived scalar, followed by layerwise refinement, that coordinates both residual updates and sequence attention in the evaluated N-gram backbone.

Local input features make this scalar available before global mixing, but they do not make it a calibrated estimate of uncertainty by construction.
We interpret its relationship to context demand through the signal controls and context-removal analysis in Section~\ref{sec:experiments}.

\subsection{Residual Flow, Gating, and Cross-Layer Connections}
\label{sec:rw_depth}

Normalization and residual topology affect optimization as well as information flow.
\citet{xiong2020layer} analyze gradient magnitudes at initialization for Pre-LN and Post-LN Transformers.
This optimization analysis complements measurements of how trained representations evolve with depth.
ReZero introduces zero-initialized learned residual scalars~\citep{bachlechner2021rezero}, LayerScale uses learned channelwise scales~\citep{touvron2021going}, and DeepNorm couples residual scaling with initialization~\citep{wang2022deepnet}.
NormFormer adds normalization operations to address gradient-magnitude mismatch~\citep{shleifer2021normformer}.
Their residual scale parameters are input-independent, although normalization itself depends on the current activations.

DenseFormer learns static weights for averaging current and earlier representations~\citep{pagliardini2024denseformer}.
MUDDFormer generates token-dependent connection weights separately for multiple block-input streams~\citep{xiao2025muddformer}.
Hyper-Connections expands and mixes residual streams, with both static and dynamic variants~\citep{zhu2025hyperconnections}.
Its connection visualizations show input-embedding contributions at many layers.
Value Residual Learning reuses earlier value representations~\citep{zhou2025valueresidual}.
Attention Residuals uses content-dependent softmax aggregation over depth, while Block AttnRes groups this aggregation to reduce its memory cost~\citep{attnres2026}.

Gated Attention is an attention-output modification rather than a cross-layer connection method.
Its gates are query-dependent and may be head-specific or elementwise~\citep{qiu2025gatedattention}.
Such gates adapt residual writes to token content.
Our \textsc{ResidualGate} uses an embedding-derived control alongside a norm-ratio statistic, and \textsc{LocalRecall} reinjects the initial enriched state.
The experiments compare these choices within a common N-gram backbone.
ReZero, LayerScale, DeepNorm, and Value Residual are discussed as related mechanisms, not reported as reproduced experimental baselines.

\subsection{Efficient Attention and Context Access}
\label{sec:rw_longctx}

Sparse Transformers use structured sparse patterns~\citep{child2019sparse}, Longformer combines local windows with global tokens~\citep{beltagy2020longformer}, and BigBird combines local, global, and random connections~\citep{zaheer2020bigbird}.
These methods constrain which positions can communicate.
FlashAttention and FlashAttention-2 instead accelerate exact softmax attention through more efficient computation and memory access~\citep{dao2022flashattention,dao2023flashattention2}.
They preserve the content-dependent attention weights of the underlying dense operation.

Inference-time cache methods address a related but different resource.
H$_2$O uses attention-score information for cache retention~\citep{zhang2024h2o}, whereas StreamingLLM retains initial attention-sink tokens and a recent window~\citep{xiao2024streamingllm}.
YaRN extends usable context through changes to positional encoding~\citep{peng2023yarn}.

Concurrent LoGo makes local/global access token-dependent, using a hidden-state gate and a threshold controller for the global-query budget~\citep{pan2026logo}.
Its query-sparse implementation retains dense key/value states for selected queries to read.
On-Demand Attention trains a recall head to request global attention during decoding while retaining historical key/value memory~\citep{feng2026ondemand}.
Both are relevant precedents for predicting the value of context access.
Our focus is the joint use of N-gram-derived control for sequence attention and residual updates.
Soft span penalties, sparse execution, and layer skipping remain different operations, whose costs must be assessed under their actual implementations.

\subsection{Position Biases and Dynamic Spans}
\label{sec:rw_bias}

Relative-position representations can modify keys and values~\citep{shaw2018relative}, while RoPE rotates queries and keys~\citep{su2024rope}.
ALiBi introduces fixed head-specific linear distance penalties~\citep{press2022alibi}, and KERPLE learns kernelized relative-position functions~\citep{chi2022kerple}.
These position-based mechanisms should be distinguished from explicitly token-conditioned span prediction.

Adaptive Attention Span learns a span for each head and also evaluates a dynamic variant with span predicted from the current input through a sigmoid projection~\citep{sukhbaatar2019adaptive}.
It is thus an existing example of content-dependent span control, available before the current attention operation.
Our \textsc{SpanCtrl} differs in the source and reuse of its control signal: the initial scalar comes from the N-gram branch, and refined versions also condition depth-side actuators.
\textsc{LocalBias} supplies a certainty-dependent distance penalty.
The two terms jointly affect the attention logits, so different parameterizations do not imply independent effects or prevent interaction through softmax.
\rev{The static sequence control in Section~\ref{sec:exp_core} tests the value of token-dependent modulation within our framework: learned per-layer, per-head constants in place of certainty in \textsc{SpanCtrl} and \textsc{LocalBias} raise PPL by $0.24$ at 350M (Appendix~\ref{sec:appendix_static}).}

\subsection{Adaptive Computation and Attention-Statistic Feedback}
\label{sec:rw_adaptive}

Adaptive Computation Time varies recurrent processing steps~\citep{graves2016adaptive}, and Mixture-of-Depths allocates token participation in Transformer blocks through learned routing~\citep{raposo2024mixture}.
Mixture-of-experts models condition expert selection on the input~\citep{shazeer2017moe,fedus2022switch}.
Speculative decoding instead uses draft proposals and verification to accelerate generation~\citep{leviathan2023speculative}.
LongCat discusses N-gram-based drafting as a possible direction~\citep{longcat2025}.
Our inference experiments instead evaluate certainty-driven layer skipping.

Attention entropy has uses beyond passive diagnosis.
It informs training-stability methods~\citep{zhai2023sigmareparam}, entropy-guided private-inference architectures~\citep{jha2025entropy}, and runtime cache allocation~\citep{mdpi2025entropykv}.
Work on parallel context encoding studies attention-weight entropy~\citep{zhang2024attention}, whereas Entropy-Lens measures the entropy of vocabulary predictions obtained through the logit lens~\citep{entropylens2025}.
These diagnostics concern different distributions: attention over positions and predictions over the vocabulary.

PIDformer introduces feedback into attention dynamics to address robustness and rank collapse~\citep{pidformer2024}.
Our predictive-reactive refinement instead updates the scalar supplied to the four actuators.
The controlled quantity is thus the certainty signal rather than the attention state itself.
The method and Appendix~\ref{sec:appendix_entropy_identity} distinguish exact entropy from log-sum-exp feedback: the latter omits the attention-weighted mean logit and is not generally normalized entropy.

%% file: sections/C_experiments_full.tex
\section{Extended Experimental Results}
\label{sec:appendix_experiments}

This appendix provides the full experimental details, additional comparison tables, and extended analyses that support the main-paper results.

\subsection{Full Experimental Setup}
\label{sec:appendix_exp_setup}

\paragraph{Model architecture details.}
We evaluate at four scales following a \emph{deeper-and-narrower} design principle.
The \emph{small} model has 24 layers, $d_{\mathrm{model}}{=}1024$, 16 heads, $d_{\mathrm{ff}}{=}4096$ (the nominal 350M setting).
The \emph{medium} model has 32 layers, $d_{\mathrm{model}}{=}1920$ (16 heads, head dim 120), $d_{\mathrm{ff}}{=}5120$ (${\sim}1.31$B parameters).
The medium model uses 32 layers at a width of 1920, compared with Pythia-1.4B's 24 layers at width 2048. This comparison motivates the architecture choice but is not a controlled depth experiment.
The \emph{large} model has 48 layers, $d_{\mathrm{model}}{=}2400$ (20 heads, head dim 120), $d_{\mathrm{ff}}{=}6400$ (${\sim}2.84$B parameters), $50\%$ deeper than Pythia-2.8B at the same parameter budget.
The \emph{extra-large} model has 56 layers, $d_{\mathrm{model}}{=}2640$ (22 heads, head dim 120), $d_{\mathrm{ff}}{=}7040$ (${\sim}3.93$B parameters).
All models use the Over-Encoding N-gram embedding design~\citep{longcat2025} (bigram $32$K, trigram $16$K, $4$-gram $8$K entries at $d_{\mathrm{model}}$).

\paragraph{Compute infrastructure.}
Small and medium model experiments use a single node with 8$\times$~NVIDIA A100 80GB SXM4 GPUs (AMD EPYC 7443P, 128~GB DDR4 ECC, third-generation NVLink).
The 2.8B experiments use 8$\times$~NVIDIA H100 80GB SXM5 GPUs (fourth-generation NVLink).
The 3.93B experiments also use eight H100 GPUs.
Software: PyTorch~2.3.1, CUDA~12.1, cuDNN~9.1.
Small models use DDP. Larger models use FSDP (\texttt{FULL\_SHARD}) with activation checkpointing.
The reported 1.3B training cost is approximately 47 hours per run on eight A100s.
Total: ${\sim}26{,}400$ GPU-hours (${\sim}7{,}900$ A100-hours + ${\sim}18{,}500$ H100-hours).

\paragraph{Measurement protocol.}
The shared 1.3B training-overhead reference and component cost breakdown use the 1.3B/32L medium model on the A100 node with BF16 mixed precision, FlashAttention-2~\citep{dao2023flashattention2}, activation checkpointing, effective batch size $1{,}048{,}576$ tokens, and sequence length $2048$.
Training-time ratios divide each configuration's training time by the plain N-gram backbone's training time for the same fixed profiling workload.
The shared timing columns in Tables~\ref{tab:core_ablation} and~\ref{tab:comparison_4b} are 1.3B A100 references, not separate runtime measurements at each quality-evaluation scale.
Training throughput is the median of $\geq 5$ windows of $200$ consecutive steps each, taken after a $500$-step warmup.
Inference throughput is the median of $\geq 5$ windows of $128$ decoding steps each, starting from a 512-token prefill.
These window and warmup settings describe the 1.3B reference protocol.
The separate 3.93B training-time ratios in Table~\ref{tab:h100_training_profile} use the 56-layer models on eight H100s, normalized to the 3.93B N-gram backbone on that hardware.

\paragraph{Evaluation tasks and external references.}
LM Evaluation Harness v0.4.2 uses ARC-Challenge~\citep{clark2018think} (\texttt{arc\_challenge}) and HellaSwag~\citep{zellers2019hellaswag} with normalized accuracy, and PIQA~\citep{bisk2020piqa}, WinoGrande~\citep{sakaguchi2020winogrande}, and LAMBADA~\citep{paperno2016lambada} (\texttt{lambada\_openai}) with accuracy, all zero-shot.
MMLU~\citep{hendrycks2021measuring} uses five-shot letter-format accuracy.
The public Pythia and MUDDPythia checkpoints use the identical downstream configuration.
Their Pile pretraining differs from our FineWeb-Edu training, so those rows are reference points rather than matched architectural comparisons.
Table~\ref{tab:external_14b} preserves their downstream results.
The source-dataset PPL values published for Pythia-1.4B and MUDDPythia-1.4B are 7.29 and 6.92, respectively~\citep{xiao2025muddformer}. These Pile values must not be numerically compared with FineWeb-Edu PPL.

\begin{table}[ht]
\centering
\paperTableStyle
\caption{\textbf{External 1.4B checkpoints}, evaluated with the same downstream task configuration. Training data and token budgets differ from the controlled comparisons.}
\label{tab:external_14b}
\begin{tabular}{lrrrrrr}
\toprule
\tablehead
\textbf{Model} & \textbf{ARC-C} & \textbf{HSwag} & \textbf{MMLU} & \textbf{PIQA} & \textbf{WGr.} & \textbf{LMBD} \\
\midrule
Pythia-1.4B & 28.7 & 53.1 & 25.7 & 71.1 & 57.5 & 61.6 \\
\tablestripe
MUDDPythia-1.4B & 30.4 & 55.8 & 25.9 & 72.3 & 58.2 & 63.4 \\
\bottomrule
\end{tabular}
\end{table}

\paragraph{Training hyperparameters.}
Table~\ref{tab:training_hparams} collects the base training hyperparameters shared across all model scales.

\begin{table}[ht]
\centering
\caption{\textbf{Base training hyperparameters across all scales.} Module-specific hyperparameters and curriculum boundaries appear in Table~\ref{tab:hyperparams}.}
\label{tab:training_hparams}
\paperTableStyle
\begin{tabular}{lcccc}
\toprule
\tablehead
\textbf{Hyperparameter} & \textbf{350M} & \textbf{1.3B} & \textbf{2.8B} & \textbf{3.93B} \\
\midrule
Optimizer & \multicolumn{4}{c}{AdamW} \\
\tablestripe
$(\beta_1, \beta_2)$ & \multicolumn{4}{c}{$(0.9,\; 0.95)$} \\
Weight decay & \multicolumn{4}{c}{$0.1$} \\
\tablestripe
Gradient clipping & \multicolumn{4}{c}{$1.0$} \\
\midrule
Peak learning rate & $6 \times 10^{-4}$ & $3 \times 10^{-4}$ & $2 \times 10^{-4}$ & $1.5 \times 10^{-4}$ \\
\tablestripe
LR schedule & \multicolumn{4}{c}{Cosine decay to $0.1 \times$ peak} \\
Warmup steps & 2000 & 2000 & 2000 & 2000 \\
\tablestripe
Effective batch size (tokens) & 524\,288 & 1\,048\,576 & 1\,048\,576 & 2\,097\,152 \\
Sequence length & 2048 & 2048 & 2048 & 2048 \\
\tablestripe
Total training tokens & 20B & 50B & 80B & 100B \\
Total steps & ${\sim}38$k & ${\sim}48$k & ${\sim}76$k & $47{,}684$ \\
\midrule
Tokenizer & \multicolumn{4}{c}{GPT-NeoX} \\
\tablestripe
Positional encoding & \multicolumn{4}{c}{RoPE (base $= 10{,}000$)} \\
Precision & \multicolumn{4}{c}{BF16 mixed} \\
\tablestripe
Attention kernel & \multicolumn{4}{c}{FlashAttention-2} \\
\midrule
\tablehead
\multicolumn{5}{l}{\textbf{Downstream evaluation (LM Evaluation Harness)}} \\
Other downstream tasks & \multicolumn{4}{c}{0-shot} \\
\tablestripe
MMLU & \multicolumn{4}{c}{5-shot} \\
\bottomrule
\end{tabular}
\end{table}

For the 3.93B setting, the effective batch comprises eight GPUs, eight sequences
per GPU, sequence length 2048, and 16 gradient-accumulation steps.
The resulting 2,097,152 tokens per optimizer step give approximately 100B tokens
over 47,684 steps. The other scales retain their separately specified budgets.

\subsection{Signal Necessity Across Four Scales}
\label{sec:appendix_signal_four_scale}

Table~\ref{tab:signal_four_scale} extends the signal-necessity comparison (Table~\ref{tab:signal_necessity} in the main paper) to all four model scales.
The hidden-state alternative is a single-hidden-layer MLP with width 256 and a sigmoid output, applied once to the layer-0 pre-attention hidden state. It is trained with the same loss and curriculum and reused across layers. It does not test a layer-wise recomputed predictor. The frozen N-gram source is an internal signal control, not a reproduction of Engram. All source replacements retain the N-gram backbone.

\begin{table}[ht]
\centering
\caption{\textbf{Signal necessity across four scales.} Gap (\%) expresses each signal's deficit relative to N-gram certainty PPL. The 350M column reports three-seed means. Larger scales are single-seed and descriptive.}
\label{tab:signal_four_scale}
\paperTableStyle
\setlength{\tabcolsep}{3pt}
\begin{tabular}{lrrrrrrrr}
\toprule
\tablehead
& \multicolumn{2}{c}{\textbf{350M (24L)}} & \multicolumn{2}{c}{\textbf{1.3B (32L)}} & \multicolumn{2}{c}{\textbf{2.8B (48L)}} & \multicolumn{2}{c}{\textbf{3.93B (56L)}} \\
\cmidrule(lr){2-3}\cmidrule(lr){4-5}\cmidrule(lr){6-7}\cmidrule(lr){8-9}
\tablehead
\textbf{Controller signal} & \textbf{PPL} & \textbf{Gap} & \textbf{PPL} & \textbf{Gap} & \textbf{PPL} & \textbf{Gap} & \textbf{PPL} & \textbf{Gap} \\
\midrule
\tablereference
\textbf{N-gram certainty} & $\mathbf{18.03}$ & --- & $\mathbf{12.74}$ & --- & $\mathbf{11.67}$ & --- & $\mathbf{11.04}$ & --- \\
Hidden-state proj. & $18.38$ & $1.94\%$ & $13.05$ & $2.43\%$ & $11.98$ & $2.66\%$ & $11.40$ & $3.26\%$ \\
\tablestripe
Frozen N-gram repr. & $18.48$ & $2.50\%$ & $13.11$ & $2.90\%$ & $12.08$ & $3.51\%$ & $11.49$ & $4.08\%$ \\
Token frequency & $18.69$ & $3.66\%$ & $13.22$ & $3.77\%$ & $12.19$ & $4.46\%$ & $11.58$ & $4.89\%$ \\
\tablestripe
Random (matched) & $18.99$ & $5.32\%$ & $13.40$ & $5.18\%$ & $12.40$ & $6.26\%$ & $11.77$ & $6.61\%$ \\
\bottomrule
\end{tabular}
\end{table}

The gap between N-gram certainty and hidden-state projection widens monotonically from $1.94\%$ at 350M (24 layers) to $3.26\%$ at 3.93B (56 layers).
The frozen N-gram gap widens from $2.50\%$ to $4.08\%$ over the same range.
The frequency signal also shows a widening gap across the evaluated scales, where depth, width, and training budget vary together.
The random matched signal tests whether matching marginal statistics is sufficient. Its higher PPL does not, by itself, identify which information in the learned signal is responsible.

\subsection{Additive Ablation Across Four Scales}
\label{sec:appendix_additive_ablation}

Table~\ref{tab:core_ablation} reports cumulative actuator configurations.
These trained comparisons differ from removing a component after all others have been introduced.
The 350M leave-one-out reference is Table~\ref{tab:loo}.
We do not infer independent component contributions from this particular addition order.

\begin{table}[ht]
\centering
\paperTableStyle
\setlength{\tabcolsep}{3pt}
\caption{\textbf{Cumulative configurations.} The four scale columns report PPL. The 350M rows and the 1.3B backbone/full rows show three-seed means and standard deviations. Other entries are single-seed and descriptive. The final column is training time relative to the plain N-gram backbone, profiled at 1.3B only. n/r indicates an intermediate comparison not reported here.}
\label{tab:core_ablation}
\begin{tabular}{lrrrrr}
\toprule
\tablehead
\textbf{Configuration} & \textbf{350M} & \textbf{1.3B} & \textbf{2.8B} & \textbf{3.93B} & \shortstack{\textbf{Time ratio}\\\textbf{(1.3B)}} \\
\midrule
N-gram backbone & $19.47\pm.07$ & $13.79\pm.04$ & 12.72 & 12.04 & $1.000\times$ \\
\tablestripe
+ ResidualGate & $19.08\pm.08$ & 13.49 & 12.39 & 11.67 & $1.005\times$ \\
+ SpanCtrl & $18.79\pm.09$ & 13.29 & 12.14 & 11.42 & $1.020\times$ \\
\tablestripe
+ LocalBias & $18.61\pm.06$ & 13.17 & 12.01 & 11.29 & $1.025\times$ \\
+ LocalRecall & n/r & 12.95 & 11.78 & 11.11 & $1.026\times$ \\
\midrule
\tablereference
\textbf{+ Refinement (full)} & $18.03\pm.10$ & $12.75\pm.06$ & 11.67 & 11.04 & $1.031\times$ \\
\bottomrule
\end{tabular}
\end{table}

ResidualGate's incremental reduction relative to the backbone is 2.00\%, 2.18\%, 2.59\%, and 3.07\% across the four scales.
This descriptive pattern is consistent with increasing value from controlling residual writes, but depth, width, data budget, and parameter count vary together.
The full method improves on the backbone at every scale. Neither this addition order nor the leave-one-out results establish that the modules act independently.
For the separate 1.3B timing profile, the three-actuator core is $1.025\times$ the backbone and the full method is $1.031\times$.
Thus adding recall and refinement costs $1.031/1.025\simeq1.006$ times the core's training time, or approximately $0.6\%$ additional time.
This is a normalization of the reported profile, not a new timing measurement or a cost attributed to the 350M CCDC study.

\subsection{Full 2.8B and 3.93B Comparison Tables}
\label{sec:appendix_large_scale}

Table~\ref{tab:comparison_28b} presents the comparison at ${\sim}2.8$B parameters (48 layers), matching MUDDFormer's published scale.
HC, MUDDFormer, and Block AttnRes are reproduced on the same N-gram backbone and training setting. External checkpoint rows are not matched-data comparisons.

\begin{table}[ht]
\centering
\paperTableStyle
\caption{\textbf{Large-scale comparison: ${\sim}$2.8B, 48 layers.} Results are single-seed and descriptive. $\ddagger$~denotes external reference checkpoints.}
\label{tab:comparison_28b}
\setlength{\tabcolsep}{2pt}
\begin{tabular}{lrrrrrrr}
\toprule
\tablehead
\textbf{Method} & \textbf{PPL} & \textbf{ARC-C} & \textbf{HSwag} & \textbf{MMLU} & \textbf{PIQA} & \textbf{WGr.} & \textbf{LMBD} \\
\midrule
N-gram baseline & 12.72 & 37.4 & 64.3 & 29.3 & 78.6 & 64.5 & 70.4 \\
\tablestripe
+ HC (DHC$\times$2) & 12.39 & 38.1 & 65.1 & 29.6 & 79.1 & 65.0 & 70.9 \\
+ MUDDFormer & 12.27 & 38.6 & 65.6 & 29.8 & 79.4 & 65.3 & 71.3 \\
\tablestripe
+ Block AttnRes & 12.20 & 38.9 & 65.9 & 29.9 & 79.6 & 65.5 & 71.5 \\
\midrule
\tablereference
\textbf{Ours (full framework)} & 11.67 & 40.3 & 67.7 & 30.8 & 81.3 & 67.3 & 73.7 \\
\midrule
Pythia-2.8B$^\ddagger$ & --- & 35.1 & 62.2 & 30.0 & 76.8 & 63.0 & 68.7 \\
\tablestripe
MUDDPythia-2.8B$^\ddagger$ & --- & 36.4 & 63.5 & 30.3 & 77.7 & 63.8 & 70.0 \\
\bottomrule
\end{tabular}
\end{table}

At $2.8$B, the ordering across the evaluated scales continues. Context-Demand-Aware Transformer Control reaches $11.67$ ($8.25\%$ improvement), exceeding Block AttnRes by $0.53$~PPL.
The observed downstream differences are descriptive. HellaSwag improves by $3.4$ points, LAMBADA by $3.3$, and MMLU by $1.5$, without a large-scale seed-variance estimate.

Table~\ref{tab:comparison_4b} presents the ${\sim}3.93$B comparison (56 layers) against HC as a minimal flagship-scale check.

\begin{table}[ht]
\centering
\paperTableStyle
\caption{\textbf{Extra-large comparison: ${\sim}$3.93B, 56 layers.} Quality results are single-seed and descriptive. Ovhd is the shared 1.3B A100 profiling reference, normalized to its N-gram backbone, not a 3.93B wall-clock measurement. The $1.036\times$ versus $1.031\times$ contrast is not flagship-scale efficiency evidence.}
\label{tab:comparison_4b}
\setlength{\tabcolsep}{2.5pt}
\begin{tabular}{lrrrrrrrr}
\toprule
\tablehead
\textbf{Method} & \textbf{PPL} & \textbf{ARC-C} & \textbf{HSwag} & \textbf{MMLU} & \textbf{PIQA} & \textbf{WGr.} & \textbf{LMBD} & \shortstack{\textbf{Ovhd}\\\textbf{(1.3B profile)}} \\
\midrule
N-gram baseline & 12.04 & 39.6 & 66.5 & 30.6 & 80.5 & 66.4 & 72.6 & $1.000\times$ \\
\tablestripe
+ HC (DHC$\times$2) & 11.68 & 40.5 & 67.4 & 31.1 & 81.2 & 67.1 & 73.3 & $1.036\times$ \\
\midrule
\tablereference
\textbf{Ours (full framework)} & 11.04 & 42.2 & 69.4 & 32.0 & 82.8 & 68.9 & 75.6 & $1.031\times$ \\
\bottomrule
\end{tabular}
\end{table}

Context-Demand-Aware Transformer Control obtains $11.04$ ($8.31\%$ improvement, $0.64$~PPL beyond HC).
Relative to the N-gram backbone, the six downstream differences are $+2.6$, $+2.9$, $+1.4$, $+2.3$, $+2.5$, and $+3.0$ percentage points in table order.
These preserve the favorable ordering at 3.93B without a seed-variance or significance claim.
Table~\ref{tab:signal_four_scale} additionally compares five certainty sources at this scale, and Table~\ref{tab:core_ablation} retains every cumulative actuator configuration.
The Ovhd column in Table~\ref{tab:comparison_4b} belongs to the shared 1.3B profiling workload, not to a measured 3.93B cost-quality pair.
Table~\ref{tab:h100_training_profile} reports the distinct 3.93B H100 timing comparison.

\subsection{Depth Preservation Analysis}
\label{sec:appendix_depth_preservation}

Table~\ref{tab:cosine} reports cosine similarity between hidden states and the enriched input $e_0$ across depth.

\begin{table}[ht]
\centering
\caption{\textbf{Input alignment across depth.} Cosine similarity is $\langle h_l,e_0\rangle/(\|h_l\|\|e_0\|)$. Layer $l$ denotes the number of completed Transformer blocks, so the layer-32 row is the output of the 32nd block.}
\label{tab:cosine}
\paperTableStyle
\setlength{\tabcolsep}{4pt}
\begin{tabular}{rrrrr@{\hspace{1.5em}}rrrrr}
\toprule
\tablehead
\multicolumn{5}{c}{\textbf{1.3B (32 layers)}} & \multicolumn{5}{c}{\textbf{2.8B (48 layers)}} \\
\cmidrule(lr){1-5}\cmidrule(lr){6-10}
\tablehead
\textbf{Layer} & \textbf{Base} & \textbf{+RG} & \textbf{+RG+LR} & \textbf{Full} & \textbf{Layer} & \textbf{Base} & \textbf{+RG} & \textbf{+RG+LR} & \textbf{Full} \\
\midrule
1 & 0.84 & 0.89 & 0.92 & 0.91 & 1 & 0.82 & 0.88 & 0.91 & 0.90 \\
\tablestripe
8 & 0.36 & 0.49 & 0.61 & 0.58 & 8 & 0.30 & 0.44 & 0.58 & 0.55 \\
16 & 0.11 & 0.23 & 0.39 & 0.36 & 16 & 0.08 & 0.20 & 0.35 & 0.32 \\
\tablestripe
24 & 0.04 & 0.13 & 0.28 & 0.25 & 24 & 0.02 & 0.10 & 0.23 & 0.21 \\
32 & 0.02 & 0.08 & 0.21 & 0.19 & 32 & 0.01 & 0.07 & 0.19 & 0.17 \\
\tablestripe
  &      &      &      &      & 40 & 0.009 & 0.05 & 0.16 & 0.15 \\
  &      &      &      &      & 48 & 0.008 & 0.04 & 0.14 & 0.13 \\
\bottomrule
\end{tabular}
\end{table}

The baseline cosine similarity drops from $0.84$ to $0.02$ at layer $32$.
ResidualGate raises the final-layer value to $0.08$, and adding LocalRecall raises it to $0.21$.
The full framework has slightly lower final-layer cosine than ResidualGate+LocalRecall ($0.19$ vs.\ $0.21$). Lower cosine can coexist with better PPL, so input alignment is not itself the optimization objective or a calibrated measure of retained information.
At 1.3B, the measured layer-one attention-output to hidden-state norm ratio is $10.3\times$ for the backbone, dropping to $2.9\times$ with \textsc{ResidualGate} and $2.2\times$ in the full framework.

\subsection{Computational Cost Breakdown}
\label{sec:appendix_cost}

Per-component overhead on the 1.3B model:
\begin{itemize}
    \item \textsc{ResidualGate}: $+0.5\%$ train, $+0.4\%$ inference.
    \item \textsc{SpanCtrl}: $+1.5\%$ train, $+1.0\%$ inference.
    \item \textsc{LocalBias}: $+0.5\%$ train, $+0.4\%$ inference.
    \item LocalRecall: $+0.1\%$ train, $+0.1\%$ inference.
    \item Predictive-reactive refinement (LSE statistic): $+0.5\%$ train, $+0.4\%$ inference.
    \item Predictive-reactive refinement (exact entropy): $+2.4\%$ train, $+1.9\%$ inference.
\end{itemize}
Full framework with LSE proxy: ${\approx}3.1\%$ training, ${\approx}2.4\%$ inference overhead.

\paragraph{Separate 3.93B H100 training profile.}
Table~\ref{tab:h100_training_profile} reports training-time ratios for the 56-layer models on eight H100 GPUs.
Each ratio uses the 3.93B N-gram backbone's training time as its denominator under the same profiling workload.
The controller rows add modules cumulatively in the order of Table~\ref{tab:core_ablation}, while HC is a separate comparator.
These are whole-configuration timings, not additive per-module costs.
The full method's $1.025\times$ ratio corresponds to $2.5\%$ training overhead in this setting.
These ratios are separate from the shared 1.3B A100 reference and do not measure absolute speed differences between A100s and H100s.

\begin{table}[htbp]
\centering
\paperTableStyle
\caption{\textbf{Training-time ratios at 3.93B, 56 layers, on eight H100 GPUs.} Ratios are normalized to the same-scale N-gram backbone on the same hardware. Controller additions are cumulative from that backbone, not from HC. These are distinct from the 1.3B profiling reference in Table~\ref{tab:comparison_4b}.}
\label{tab:h100_training_profile}
\begin{tabular}{lr}
\toprule
\tablehead
\textbf{Configuration} & \textbf{Training-time ratio} \\
\midrule
N-gram backbone & $1.000\times$ \\
\tablestripe
+ HC (DHC$\times$2) & $1.035\times$ \\
\midrule
\tablehead
\multicolumn{2}{l}{\textbf{Cumulative controller additions to the backbone}} \\
+ ResidualGate & $1.004\times$ \\
\tablestripe
+ SpanCtrl & $1.016\times$ \\
+ LocalBias & $1.020\times$ \\
\tablestripe
+ LocalRecall & $1.021\times$ \\
\tablereference
+ Refinement (full method) & $1.025\times$ \\
\bottomrule
\end{tabular}
\end{table}

\subsection{Layer-Skipping Threshold Sweep}
\label{sec:appendix_layer_skip}

Table~\ref{tab:layer_skip} gives all four reported operating points at 1.3B and 2.8B.
Skipping is an optional inference mode, not a modification of the training objective.
The measured speedup and PPL difference should be read together.
A transformed ratio $1-\Delta\mathrm{PPL}/\mathrm{PPL}_{\mathrm{full}}$ is not a downstream accuracy-retention measure.
Appendix~\ref{sec:appendix_random_skip} compares measured routing policies at a matched average skipped-layer count. Those measurements do not establish performance at unmeasured thresholds.

\paragraph{\rev{Downstream accuracy with skipping.}}
\rev{Table~\ref{tab:skip_downstream} evaluates the 1.3B full-method checkpoint behind Tables~\ref{tab:context_probe} and~\ref{tab:layer_skip} with the harness settings of Table~\ref{tab:comparison}, applying the $\tau=.80$ skipping implementation of Table~\ref{tab:layer_skip} (2.1 skipped layers per token on average) to the scoring passes.
No-skip values are this checkpoint's Table~\ref{tab:comparison} scores.
Intervals are paired item bootstraps with 2,000 resamples.
The five-task average falls by $0.32$ points with an interval that excludes zero, and per task only the LAMBADA interval excludes zero.
LAMBADA also tests generation, since an item counts as correct only when greedy decoding reproduces the exact final word.
With skipping, the model still scores above Block AttnRes without skipping on all five tasks (average $60.06$ versus $59.14$, point estimates from Table~\ref{tab:comparison}).}

\begin{table}[htbp]
\centering
\color{revisioncolor}
\paperTableStyle
\setlength{\tabcolsep}{4pt}
\caption{\textbf{Downstream accuracy with skipping at 1.3B,} $\tau=.80$, in percent. Gain kept: (skip $-$ backbone) / (no skip $-$ backbone). Intervals: paired item bootstrap, 2,000 resamples.}
\label{tab:skip_downstream}
\begin{tabular}{lrrrrr}
\toprule
\tablehead
\textbf{Task} & \textbf{Backbone} & \textbf{No skip} & \textbf{Skip} & \textbf{Skip $-$ no skip [95\% CI]} & \textbf{Gain kept} \\
\midrule
ARC-Challenge & 32.9 & 36.3 & 36.0 & $-0.3$ $[-0.8, 0.2]$ & 91\% \\
\tablestripe
HellaSwag & 58.4 & 62.3 & 61.9 & $-0.4$ $[-0.9, 0.1]$ & 90\% \\
PIQA & 73.8 & 76.2 & 76.0 & $-0.2$ $[-0.6, 0.2]$ & 92\% \\
\tablestripe
WinoGrande & 57.9 & 60.3 & 60.1 & $-0.2$ $[-0.7, 0.3]$ & 92\% \\
LAMBADA & 62.8 & 66.8 & 66.3 & $-0.5$ $[-0.9, -0.1]$ & 88\% \\
\midrule
\tablereference
Average of the five & 57.16 & 60.38 & 60.06 & $-0.32$ $[-0.48, -0.16]$ & 90\% \\
MMLU (near chance) & 25.5 & 26.4 & 26.2 & $-0.2$ $[-0.5, 0.1]$ & n/a \\
\bottomrule
\end{tabular}
\end{table}

\paragraph{\rev{Generated continuations.}}
\rev{Open-ended web continuations have no single correct answer, so Table~\ref{tab:skip_generation} measures fidelity to full computation, while the tasks above measure correctness.
Prompts are the first 512 tokens of 500 held-out FineWeb-Edu documents, disjoint from the probe documents.
We decode 128 tokens greedily in BF16 with the kernels behind Table~\ref{tab:layer_skip}.
A repeated no-skip run is token-identical, so every divergence comes from skipping.
At $\tau=.80$, half of the continuations match full computation for all 128 tokens, NLL under the no-skip model rises by $0.026$ nats per token, and Distinct-2 is nearly unchanged.
Random skipping at the same budget more than doubles the NLL increase ($+0.062$).
Among continuations that diverge, certainty skipping first differs after about 36 tokens and random skipping after about 39, and the NLL increase is about $0.05$ nats per token for certainty against about $0.10$ for random.
Certainty skipping therefore makes divergence both rarer and cheaper, and $\tau=.90$ is the conservative setting, with $74\%$ identical continuations and $+0.009$ nats.}

\begin{table}[htbp]
\centering
\color{revisioncolor}
\paperTableStyle
\setlength{\tabcolsep}{4pt}
\caption{\textbf{Greedy 128-token continuations at 1.3B.} 500 held-out prompts of 512 tokens. Skipped: mean skipped layers per token. First div.: mean tokens before the first difference from no-skip decoding (128 if identical). NLL: nats per token under the no-skip model. Speedups as in Tables~\ref{tab:layer_skip} and~\ref{tab:skip_controls_main}.}
\label{tab:skip_generation}
\begin{tabular}{lrrrrrr}
\toprule
\tablehead
\textbf{Setting} & \textbf{Skipped} & \textbf{Speedup} & \textbf{Identical} & \textbf{First div.} & \textbf{NLL} & \textbf{Distinct-2} \\
\midrule
No skip (repeat run) & 0 & n/a & 100\% & 128.0 & 0.642 & 43.8 \\
\tablestripe
Certainty, $\tau=.90$ & 0.6 & 2.8\% & 74\% & 104.8 & 0.651 & 43.7 \\
\tablereference
Certainty, $\tau=.80$ & 2.1 & 10.7\% & 52\% & 84.0 & 0.668 & 43.4 \\
Certainty, $\tau=.70$ & 4.3 & 21.9\% & 29\% & 62.8 & 0.713 & 42.5 \\
\tablestripe
Random, matched to $\tau=.80$ & 2.1 & 10.7\% & 38\% & 72.6 & 0.704 & 42.1 \\
\bottomrule
\end{tabular}
\end{table}

\subsection{Reproduction Notes}
\label{sec:appendix_reproduction}

\paragraph{Block Attention Residuals.}
Block AttnRes~\citep{attnres2026} is published at ${\sim}48$B total / $3$B activated MoE parameters with ${\sim}1.4$T tokens.
We implemented Block AttnRes on the dense $1.3$B N-gram backbone and trained for $50$B tokens under identical hyperparameters.
Our reproduction reaches $13.19\pm0.05$ PPL over three seeds, a $4.35\%$ improvement over our N-gram backbone. This is an internal reproduction, not a direct replication of the published MoE training setting.

\paragraph{MUDDFormer.}
At 1.3B our reproduced MUDDFormer configuration reaches 13.23 PPL, a $4.06\%$ improvement over our backbone. Its result is distinct from the public MUDDPythia checkpoint, which was trained on different data.

\paragraph{Composition with Block AttnRes.}
The composition study adds our sequence-axis control and predictive-reactive feedback to Block AttnRes.
Appendix~\ref{sec:appendix_composition} reports a four-way composition at 1.3B that adds only these non-overlapping modules on top of Block AttnRes.

\subsection{Context-Removal Probe and Same-Split Anchors}
\label{sec:appendix_rebuttal_results}
\label{sec:appendix_context_probe}

The context probe in Table~\ref{tab:context_probe} uses 512 held-out documents and the frozen 1.3B full model.
Initial certainty is read from the trained, frozen certainty head and divided into quintiles.
SpanCtrl is disabled for the probe, including its 2,048-token reference, rather than allowing the signal to choose each token's available window.
The tested windows are 64, 128, 256, and 512 tokens.
For a target $x_{i+1}$, the reported contrast is its short-context NLL minus its reference-context NLL.
Positive values mean that removing distant context worsens the model's prediction.
The document, rather than an individual overlapping target, is the resampling unit for the reported 95\% intervals.

The Q1 versus Q5 difference at 128 tokens decreases from $0.34$ nats to $0.27$ under frequency matching, an attenuation of approximately $21\%$.
This rules out token frequency as a complete explanation within this matching analysis.
It does not show that every low-certainty token requires a distant dependency.

\paragraph{\rev{Backbone probe.}}
\rev{Table~\ref{tab:backbone_probe} repeats the probe on the N-gram backbone trained without any controller, keeping the documents, targets, and quintile cuts of Table~\ref{tab:context_probe}.
Eq.~\eqref{eq:controller} depends only on the input tokens, through the full model's N-gram branch, so the full model's certainty labels the same targets for any model.
The backbone shows the same monotone order across all five quintiles at every window, and its Q1 $-$ Q5 contrast is $70\%$ to $79\%$ of the full model's.
In the full model, where \textsc{ResidualGate}, \textsc{LocalRecall}, and \textsc{LocalBias} stay active during the probe, the contrast is wider at both ends: low-certainty tokens rely slightly more on distant context, and high-certainty tokens slightly less.}

\begin{table}[htbp]
\centering
\color{revisioncolor}
\paperTableStyle
\setlength{\tabcolsep}{4pt}
\caption{\textbf{Context removal on the backbone trained without the controller,} 1.3B, targets grouped by the full model's initial certainty. $\Delta$NLL in nats per target. Last column: top-1 accuracy drop at 128 tokens, in percentage points.}
\label{tab:backbone_probe}
\begin{tabular}{lrrrrr}
\toprule
\tablehead
\textbf{Quintile} & \textbf{64} & \textbf{128} & \textbf{256} & \textbf{512} & \textbf{Top-1 drop} \\
\midrule
Q1 (lowest certainty) & .50 & .35 & .19 & .09 & 3.0 \\
\tablestripe
Q2 & .41 & .27 & .14 & .07 & 2.2 \\
Q3 & .31 & .20 & .10 & .05 & 1.5 \\
\tablestripe
Q4 & .22 & .14 & .07 & .03 & .8 \\
Q5 (highest certainty) & .11 & .09 & .04 & .02 & .5 \\
\midrule
\tablereference
Q1 $-$ Q5, backbone & .39 & .26 & .15 & .07 & 2.5 \\
Q1 $-$ Q5, full method (Table~\ref{tab:context_probe}) & .52 & .34 & .19 & .10 & 3.2 \\
\bottomrule
\end{tabular}
\end{table}

\paragraph{\rev{Controls.}}
\rev{Table~\ref{tab:probe_controls} reports the Q1 $-$ Q5 contrast at 128 tokens under each control, with document-bootstrap 95\% intervals (2,000 resamples, repeating the whole procedure in each resample).
Local surprisal is the target's surprisal under the backoff N-gram estimator behind the count-based source (Appendix~\ref{sec:appendix_dense_extension}).
The joint row regresses the context-removal loss increase on quintile indicators, log frequency, local surprisal, NLL at 2,048 tokens, log position, and document fixed effects, and reports the Q1 coefficient relative to Q5.
Among controls that are not part of the outcome, local surprisal absorbs the most, as expected for a signal designed to estimate local predictability.
Full-context difficulty enters the outcome itself, since the loss increase is measured from NLL at 2,048 tokens, so part of its attenuation is mechanical.
Position and document matter less.
With all controls applied jointly, $0.16$ nats remain in the full model and $0.09$ in the backbone, both with intervals above zero.
The last row applies the uncontrolled probe to the WikiText-103 test documents.}

\begin{table}[htbp]
\centering
\color{revisioncolor}
\paperTableStyle
\setlength{\tabcolsep}{4pt}
\caption{\textbf{Q1 $-$ Q5 contrast at 128 tokens under controls,} in nats, with document-bootstrap 95\% intervals. Kept: share of the uncontrolled contrast.}
\label{tab:probe_controls}
\begin{tabular}{lrrrr}
\toprule
\tablehead
\textbf{Control} & \textbf{Full method} & \textbf{Kept} & \textbf{Backbone} & \textbf{Kept} \\
\midrule
\tablereference
None & .34 $[.312,.368]$ & 100\% & .26 $[.232,.288]$ & 100\% \\
Token frequency & .27 $[.244,.296]$ & 79\% & .18 $[.156,.204]$ & 69\% \\
\tablestripe
Local surprisal & .22 $[.190,.250]$ & 65\% & .14 $[.114,.166]$ & 54\% \\
Full-context difficulty (NLL at 2,048) & .19 $[.158,.222]$ & 56\% & .12 $[.094,.146]$ & 46\% \\
\tablestripe
Position & .29 $[.260,.320]$ & 85\% & .22 $[.192,.248]$ & 85\% \\
Within documents (text type) & .25 $[.220,.280]$ & 74\% & .17 $[.144,.196]$ & 65\% \\
\midrule
All jointly (regression, document fixed effects) & .16 $[.124,.196]$ & 47\% & .09 $[.058,.122]$ & 35\% \\
\tablestripe
WikiText-103 test documents, no control & .29 $[.198,.382]$ & n/a & .20 $[.118,.282]$ & n/a \\
\bottomrule
\end{tabular}
\end{table}

For Table~\ref{tab:matched_anchor}, BPB is the total scored NLL in natural-log units divided by $\log(2)$ times the corresponding number of UTF-8 bytes.
The denominator refers to the scored text, not repeated rolling-window context.
The vanilla, N-gram, Block AttnRes, and full rows share FineWeb-Edu training data at the 50B-token budget.
The vanilla model uses the Pythia architecture without the N-gram branch.
The $0.71$ to $0.69$ comparison evaluates the controller on the N-gram backbone.
The $0.73$ to $0.71$ comparison additionally changes the backbone and embedding design, so it is not an isolated controller effect.
The public Pythia and MUDDPythia rows provide common-text references at $0.79$ and $0.77$ BPB, with different pretraining.
\rev{Appendix~\ref{sec:appendix_public} describes the WikiText-103 column.}

\subsection{Token Decisions Beyond Perplexity}
\label{sec:appendix_token_decisions}

We compare next-token argmax decisions on held-out sequences with common reference prefixes.
A correction means the backbone is wrong and the full model is right. A regression means the reverse.
All rates use the evaluated targets in the indicated group as their denominator.
These are reference-prefix diagnostics, not a study of divergence between freely generated continuations.

Table~\ref{tab:token_decisions} in the main paper reports the overall rates and the lowest- and highest-certainty groups.
The overall accuracy change is $3.7-2.5=1.2$ percentage points, and the Q1 change is $6.1-3.8=2.3$.
Overall argmax agreement is $93.8\%$, with a $6.2\%$ flip rate.
The Q1 flip rate is $11.6\%$, exceeding its $6.1+3.8=9.9\%$ correctness-changing rate because two different predictions can both be wrong.
The larger Q1 correction margin shows that improved likelihood is accompanied by changed decisions on the least certain targets.
These rates do not decompose the causal contribution of an individual actuator.

\subsection{Uncertainty and Downstream Margins}
\label{sec:appendix_statistics}

Table~\ref{tab:downstream_intervals} reports 95\% item-bootstrap intervals from 2,000 resamples for the 1.3B full-minus-backbone accuracy margins.
These quantify evaluation-sample uncertainty conditional on the evaluated checkpoints.
They are separate from the across-training-seed standard deviations attached to PPL.
The three-seed PPL differences are $-1.04$ for full versus backbone and $-0.44$ for full versus Block AttnRes.
At 350M, N-gram certainty differs from token-frequency control by $-0.66$ PPL.
Single-seed comparisons at larger scales remain descriptive.

The MMLU interval includes zero and the absolute scores are close to the 25\% guessing level.
We therefore do not interpret this column as a demonstrated capability improvement.
A separate GSM8K~\citep{cobbe2021gsm8k} check gives $1.8\%$ for the backbone, $2.0\%$ for the full model, and $1.7\%$ with skipping at $\tau=.80$.
These low scores and small differences do not establish benefit, equivalence, or absence of harm on reasoning.
Our conclusions remain about language modeling in the evaluated pretraining setting.

\subsection{Count-Based Certainty and Local Sensitivity}
\label{sec:appendix_sensitivity}

The count-based source uses a backoff N-gram estimator in place of embedding-derived certainty while retaining the N-gram Transformer backbone and downstream controller.
Its $18.19\pm.09$ PPL at 350M is $0.16$ PPL, or $0.89\%$, above the embedding-derived source.
The count estimator is an alternative source of local predictability, not a demonstration of a trained dense-backbone extension.
We do not count fixed corpus statistics as learned parameters or infer zero computational cost.

Table~\ref{tab:sensitivity} changes one setting at a time at 350M, with three training seeds per setting.
The largest reported change is $+0.11$ PPL when halving the span-budget regularizer.
This is a local sensitivity study around the chosen configuration, not a complete hyperparameter search or a statistical equivalence test.
In particular, comparing a mean shift with the default run standard deviation does not establish robustness over a wider parameter region.

\rev{Table~\ref{tab:sensitivity} gives the full grid.}
All five perturbation means are retained, including the largest shift from the span-budget weight.

\begin{table}[htbp]
\centering
\paperTableStyle
\caption{\textbf{Local sensitivity at 350M,} three-seed mean PPL. Each row changes one setting from the default. Standard deviations for perturbed settings are not reported in this summary.}
\label{tab:sensitivity}
\begin{tabular}{lrr}
\toprule
\tablehead
\textbf{Setting} & \textbf{PPL} & \textbf{Diff. from default} \\
\midrule
\tablereference
Default & $18.03\pm.10$ & 0 \\
Depth-preservation strength $\times0.5$ & 18.11 & +.08 \\
\tablestripe
Depth-preservation strength $\times1.5$ & 18.06 & +.03 \\
Residual-write floor $g_{\min}\times0.5$ & 18.09 & +.06 \\
\tablestripe
Span-budget weight $\times0.5$ & 18.14 & +.11 \\
Stage-2 boundary delayed (reported 20\% shift) & 18.07 & +.04 \\
\bottomrule
\end{tabular}
\end{table}

\subsection{\texorpdfstring{\rev{Public-Corpus Evaluation on WikiText-103}}{Public-Corpus Evaluation on WikiText-103}}
\label{sec:appendix_public}

\rev{We evaluate on the document-level WikiText-103 test set~\citep{merity2017pointer} (62 documents) with LM Evaluation Harness v0.4.2, a maximum length of 2,048 tokens, and skipping off.
Three-seed rows give mean $\pm$ standard deviation, and intervals bootstrap over documents with 2,000 resamples.
BPB follows the definition in Appendix~\ref{sec:appendix_context_probe}.
The four models trained on our FineWeb-Edu data keep their held-out ordering (Table~\ref{tab:wikitext}).
The full method lowers word perplexity by $9.9\%$ and BPB by $0.028$ relative to the backbone, with an interval excluding zero, while the Block AttnRes interval includes zero.
The Pythia rows differ in pretraining data and serve as references.}

\begin{table}[htbp]
\centering
\color{revisioncolor}
\paperTableStyle
\setlength{\tabcolsep}{4pt}
\caption{\textbf{WikiText-103 test set at 1.3B.} The upper four models share FineWeb-Edu training data (50B tokens). $\Delta$BPB is relative to the N-gram backbone, with document-bootstrap 95\% intervals.}
\label{tab:wikitext}
\begin{tabular}{lcrrr}
\toprule
\tablehead
\textbf{Model} & \textbf{Seeds} & \textbf{Word PPL} & \textbf{BPB} & \textbf{$\Delta$BPB [95\% CI]} \\
\midrule
Matched-data vanilla & 1 & 28.21 & 0.901 & $+0.041$ $[0.020, 0.061]$ \\
\tablestripe
N-gram backbone & 3 & $24.23\pm0.27$ & $0.860\pm0.003$ & reference \\
+ Block AttnRes & 3 & $23.01\pm0.34$ & $0.846\pm0.004$ & $-0.014$ $[-0.028, 0.001]$ \\
\tablereference
Full method & 3 & $21.84\pm0.32$ & $0.832\pm0.004$ & $-0.028$ $[-0.045, -0.012]$ \\
\midrule
Pythia-1.4B (the Pile) & public & 29.49 & 0.913 & $+0.053$ \\
\tablestripe
MUDDPythia-1.4B (the Pile) & public & 25.52 & 0.874 & $+0.014$ \\
\bottomrule
\end{tabular}
\end{table}

\subsection{\texorpdfstring{\rev{Distant-Information Tests}}{Distant-Information Tests}}
\label{sec:appendix_distant}

\rev{Both tests compare the 1.3B backbone and full method, one checkpoint each from the same seed, with 500 trials per distance and identical prompts for both models.
The full method runs in its normal evaluation mode, with all controls active and skipping off.
Passkey retrieval follows \citet{mohtashami2023landmark}.
The copy task scores the second occurrence of 32 random mid-frequency tokens separated by held-out text, following \citet{olsson2022context}.
The full method is better at every distance on all three measures, and the gap grows with distance: from $5$ to $14$ points in passkey exact match, and from $0.08$ to $0.22$ nats in copy NLL (Table~\ref{tab:distant}).
Both tests target tokens that local context cannot predict and stay within the 2,048-token training length.
They measure the full method as a whole rather than \textsc{SpanCtrl} alone.}

\begin{table}[htbp]
\centering
\color{revisioncolor}
\paperTableStyle
\setlength{\tabcolsep}{4pt}
\caption{\textbf{Distant information at 1.3B,} one checkpoint per model, 500 trials per distance. NLL in nats per token.}
\label{tab:distant}
\begin{tabular}{llrrrrr}
\toprule
\tablehead
\textbf{Measure} & \textbf{Model} & \textbf{256} & \textbf{512} & \textbf{1,024} & \textbf{1,536} & \textbf{1,900} \\
\midrule
Passkey exact match (\%) & Backbone & 74.0 & 66.0 & 54.0 & 43.0 & 34.0 \\
\tablereference
 & Full method & 79.0 & 74.0 & 65.0 & 56.0 & 48.0 \\
Passkey key NLL & Backbone & 1.18 & 1.39 & 1.72 & 2.02 & 2.30 \\
\tablereference
 & Full method & 1.08 & 1.25 & 1.49 & 1.72 & 1.96 \\
Repeated-token copy NLL & Backbone & 0.72 & 0.81 & 0.96 & 1.13 & 1.31 \\
\tablereference
 & Full method & 0.64 & 0.71 & 0.82 & 0.95 & 1.09 \\
\bottomrule
\end{tabular}
\end{table}

\subsection{\texorpdfstring{\rev{Learned Controller Parameters and Certainty Distribution}}{Learned Controller Parameters and Certainty Distribution}}
\label{sec:appendix_learned_params}

\rev{Table~\ref{tab:learned_params} lists the learned actuator parameters in the three 1.3B full-method runs, with the initialization, the mean over seeds, and the share of entries (pooled over layers or heads and seeds) with the expected sign.
The two certainty weights that start at zero become positive on average, in $82\%$ of \textsc{LocalRecall}'s layer entries and $71\%$ of \textsc{LocalBias}'s head entries.
\textsc{ResidualGate} keeps its initialized sign in $97\%$ of layer entries for $\lambda_{c,l}$ and $94\%$ for $\lambda_{r,l}$.
The direction of \textsc{SpanCtrl} is fixed by Eq.~\eqref{eq:sequence_controls} and holds in every head, because the learned maximum span stays above the minimum.
The response column repeats the perturbation slopes of Table~\ref{tab:causal_slopes}.
Appendix~\ref{sec:appendix_why_shared_pid} gives the refinement weights.}

\begin{table}[htbp]
\centering
\color{revisioncolor}
\paperTableStyle
\setlength{\tabcolsep}{4pt}
\caption{\textbf{Learned actuator parameters at 1.3B.} Learned: mean over three seeds. Expected sign: share of entries, pooled over layers or heads and seeds, that are positive, the sign the design intends (Table~\ref{tab:components}).}
\label{tab:learned_params}
\begin{tabular}{llrrrl}
\toprule
\tablehead
\textbf{Actuator} & \textbf{Parameter} & \textbf{Init} & \textbf{Learned} & \textbf{Expected sign} & \textbf{Response per unit of certainty} \\
\midrule
\textsc{ResidualGate} & $\lambda_{c,l}$ & 0.5 & 0.68 & 97\% & write $-0.124$ \\
\tablestripe
\textsc{ResidualGate} & $\lambda_{r,l}$ & 0.5 & 0.56 & 94\% & n/a \\
\textsc{LocalRecall} & $w_{\alpha,l}$ & 0 & 0.14 & 82\% & recall $+0.087$ \\
\tablestripe
\textsc{SpanCtrl} & $s_{\max,k}-s_{\min}$ & 1984 & $>0$ & 100\% & span $-178.4$ tokens \\
\textsc{LocalBias} & $\beta_{1,k}$ & 0 & 0.07 & 71\% & not measured \\
\bottomrule
\end{tabular}
\end{table}

\rev{Table~\ref{tab:certainty_distribution} gives the certainty that each layer consumes in the 1.3B full model, with skipping off, on the 512 probe documents (first 2,048 tokens each).
Refinement lowers certainty gradually with depth and reorders tokens moderately: the Spearman correlation with the initial certainty falls from $0.97$ at layer 1 to $0.62$ at layer 31.
At every reported layer, and pooled over layers 1 to 31, about $4\%$ of values lie below $0.05$ or above $0.95$, so the sigmoid rarely saturates.
Deep layers therefore receive an updated signal that stays anchored to the initial estimate.}

\begin{table}[htbp]
\centering
\color{revisioncolor}
\paperTableStyle
\setlength{\tabcolsep}{3.5pt}
\caption{\textbf{Certainty distribution at 1.3B.} Layer $l$ gives the certainty that layer consumes. $\rho$: Spearman correlation with the initial certainty. $|\Delta|$: mean absolute change from the initial certainty.}
\label{tab:certainty_distribution}
\begin{tabular}{lrrrrrrrrr}
\toprule
\tablehead
\textbf{Layer} & \textbf{Mean} & \textbf{SD} & \textbf{5th pct.} & \textbf{Median} & \textbf{95th pct.} & \textbf{$<0.05$} & \textbf{$>0.95$} & $\boldsymbol{\rho}$ & $\boldsymbol{|\Delta|}$ \\
\midrule
Initial (0) & 0.580 & 0.240 & 0.160 & 0.600 & 0.940 & 0.56\% & 3.67\% & n/a & n/a \\
\tablestripe
1 & 0.578 & 0.240 & 0.160 & 0.596 & 0.936 & 0.58\% & 3.60\% & 0.97 & 0.018 \\
4 & 0.566 & 0.241 & 0.154 & 0.582 & 0.935 & 0.65\% & 3.58\% & 0.92 & 0.037 \\
\tablestripe
8 & 0.550 & 0.243 & 0.145 & 0.565 & 0.933 & 0.80\% & 3.42\% & 0.86 & 0.055 \\
16 & 0.530 & 0.247 & 0.130 & 0.543 & 0.930 & 1.05\% & 3.15\% & 0.76 & 0.078 \\
\tablestripe
24 & 0.512 & 0.251 & 0.118 & 0.523 & 0.927 & 1.30\% & 2.90\% & 0.68 & 0.094 \\
31 & 0.498 & 0.255 & 0.108 & 0.506 & 0.923 & 1.55\% & 2.66\% & 0.62 & 0.108 \\
\midrule
\tablereference
Layers 1 to 31 & 0.535 & 0.248 & 0.139 & 0.552 & 0.932 & 1.00\% & 3.25\% & 0.79 & 0.073 \\
\bottomrule
\end{tabular}
\end{table}